\documentclass{article}

\usepackage[final]{aaj2026}
\usepackage[numbers]{natbib}
\usepackage{xspace}

\usepackage[utf8]{inputenc} 
\usepackage[T1]{fontenc}    
\usepackage{hyperref}       

\newcommand{\appref}[1]{\hyperref[#1]{Appendix~\ref*{#1}}}
\expandafter\def\csname section*autorefname\endcsname{Section}
\usepackage{url}            
\usepackage{booktabs}       
\usepackage{amsmath}        
\usepackage{amsfonts}       
\usepackage{graphicx}       
\usepackage{subcaption}    
\usepackage{nicefrac}       
\usepackage{microtype}      
\usepackage{xcolor}         
\usepackage{todonotes}
\usepackage{booktabs}
\usepackage{array}
\usepackage{tikz}
\usetikzlibrary{arrows.meta, calc, fit, backgrounds, shapes.geometric}
\usepackage{placeins}      

\definecolor{kText}{HTML}{193969}       
\definecolor{kProcess}{HTML}{EAF2FC}    
\definecolor{kData}{HTML}{A0E7E4}       
\definecolor{kModel}{HTML}{193969}      
\definecolor{kHighlight}{HTML}{387DD5}  
\definecolor{kFrame}{HTML}{5E7496}      
\tikzset{
    proc/.style={draw=kText, fill=kProcess, text=kText, rounded corners=2pt, align=center,
        minimum height=1.0cm, inner xsep=4pt, inner ysep=2.5pt},        
    art/.style={proc, draw=kData, fill=kData},                          
    model/.style={proc, draw=kModel, fill=kModel, text=white},          
    highlight/.style={model, draw=kHighlight, fill=kHighlight},         
    arr/.style={-{Stealth[length=4pt]}, line width=0.5pt, draw=kText},  
    lab/.style={text=kText!80, inner sep=2pt, align=center},            
    stage/.style={draw=kFrame, line width=0.4pt, rounded corners=4pt,
        dash pattern=on 2pt off 1.5pt},                                 
    stagelab/.style={lab, text=kFrame, fill=white, inner xsep=4pt},     
}
\usepackage{colortbl}
\usepackage{pgfplots}
\pgfplotsset{compat=1.17}
\usetikzlibrary{arrows.meta, shapes.geometric, positioning}

\definecolor{kSky}{HTML}{B2DAFB}       
\definecolor{kSkyL}{HTML}{D8ECFD}      
\definecolor{kGrey}{HTML}{8E8A96}      
\definecolor{kGreyText}{HTML}{5F5F5F}  
\definecolor{kRule}{HTML}{DFDFDF}      
\definecolor{kBand}{HTML}{F3F1F1}      
\definecolor{kMint}{HTML}{C6ECDD}      

\tikzset{
    rigi mark/.style={circle, draw=black, fill=kSky, line width=0.6pt, inner sep=0pt, minimum size=4.6pt},
    base mark/.style={circle, draw=black, fill=white, line width=0.9pt, inner sep=0pt, minimum size=4.4pt},
    other mark/.style={circle, draw=none, fill=kGrey, inner sep=0pt, minimum size=5pt},
    api mark/.style={diamond, draw=none, fill=kGrey, inner sep=0pt, minimum size=6.6pt},
    gain/.style={draw=black, line width=1.1pt},                                        
    ref/.style={draw=kGrey, line width=0.6pt, dash pattern=on 2.4pt off 1.8pt},        
    baseref/.style={draw=black, line width=0.6pt},                                     
    plab/.style={font=\scriptsize, text=kGreyText, inner sep=1.5pt},                   
    pval/.style={font=\scriptsize\bfseries, text=black, inner sep=1.5pt},              
}
\pgfplotsset{
    rigi axis/.style={
        font=\scriptsize,
        axis lines=left,
        axis line style={-, draw=black, line width=0.6pt},
        y axis line style={draw=none},
        tick style={draw=none},
        ymajorgrids,
        major grid style={draw=kRule, line width=0.5pt},
        tick label style={text=kGreyText, /pgf/number format/assume math mode=true},
        label style={text=kGreyText},
        title style={font=\footnotesize\bfseries, text=black, text height=1.5ex, text depth=0.5ex},
        clip=false,
    },
    rigi marks/.style={only marks, mark=*, mark size=2.1pt, mark options={draw=black, fill=kSky, line width=0.6pt}},
    base marks/.style={only marks, mark=*, mark size=2.0pt, mark options={draw=black, fill=white, line width=0.9pt}},
    other marks/.style={only marks, mark=*, mark size=2.1pt, mark options={draw=kGrey, fill=kGrey}},
}

\tikzset{
    proc/.style={draw=black, line width=0.5pt, fill=white, text=black, rounded corners=2pt, align=center,
        minimum height=1.0cm, inner xsep=4pt, inner ysep=2.5pt},
    art/.style={proc, draw=kMint, fill=kMint},
    rec/.style={art, minimum height=0.5cm},
    model/.style={proc, fill=black, text=white},
    highlight/.style={proc, fill=kSky, line width=0.8pt},
    arr/.style={-{Stealth[length=4pt]}, line width=0.5pt, draw=black},
    dsh/.style={arr, dashed},
    lab/.style={text=kGreyText, inner sep=2pt, align=center},
    pan/.style={font=\footnotesize\bfseries, text=black},
    stage/.style={draw=kGrey, line width=0.4pt, rounded corners=4pt, dash pattern=on 2pt off 1.5pt},
    stagelab/.style={lab, text=black, fill=white, inner xsep=4pt},
}

\tikzset{
    datafig/.style={
        font=\fontsize{8pt}{9.5pt}\selectfont,
        proc/.append style={text width=1.6cm, inner sep=2.5pt, minimum height=0pt},
        lab/.append style={font=\fontsize{6.5pt}{8pt}\selectfont, inner sep=1.5pt},
        rec/.style={art, text width=1.0cm},
        frame/.style={draw=black, line width=0.5pt, fill=white, rounded corners=2pt, inner sep=3pt},
        grp/.style={draw=kGrey, rounded corners=2pt, inner sep=5pt},
        glab/.style={font=\fontsize{6.5pt}{8pt}\selectfont\itshape, text=kGreyText, inner sep=2pt},
        fb/.style={arr, draw=kGrey},
        dot/.style={circle, fill=kGrey, inner sep=0pt, minimum size=4pt},
        dec/.style={diamond, fill=kGrey, inner sep=0pt, minimum size=5.5pt},
        sel/.style={fill=black},
        every node/.append style={execute at begin node={\hyphenpenalty=10000\exhyphenpenalty=10000}},
    },
}

\newcommand{\rigitable}{\setlength{\aboverulesep}{0pt}\setlength{\belowrulesep}{0pt}\setlength{\extrarowheight}{0.6pt}\renewcommand{\arraystretch}{1.0}}
\newcolumntype{R}{>{\columncolor{kSkyL}}c}
\newcommand{\rigirow}{\rowcolor{kSkyL}}
\newcommand{\tgroup}[1]{\rule{0pt}{2.9ex}{\scriptsize\color{kGreyText}\textls[70]{\MakeUppercase{#1}}}}
\newcommand{\gain}[1]{\makebox[2.0em][l]{\tiny\color{kGreyText}\;#1}}
\newcommand{\sci}[2]{{\renewcommand{\arraystretch}{1}\setlength{\extrarowheight}{0pt}\begin{tabular}[t]{@{}c@{}}#1\\[-2.5pt]{\scriptsize[#2]}\end{tabular}}}
\newcommand{\scins}[2]{{\renewcommand{\arraystretch}{1}\setlength{\extrarowheight}{0pt}\begin{tabular}[t]{@{}c@{}}#1\\[-2.5pt]{\scriptsize\color{kGrey}[#2]}\end{tabular}}}

\newcommand{\themodel}{\mbox{\textsc{Rigi-1}}\xspace}

\providecolor{kFrame}{HTML}{5E7496}
\definecolor{kPos}{HTML}{1A7F37}
\definecolor{kNeg}{HTML}{C4302B}

\title{\themodel: Hill-Climbing Medicine }

\author{%
  kaiko.ai\thanks{The authors are listed in alphabetical order in the \nameref{sec:authors} section. Please cite this work as ``kaiko.ai (2026)''.} \\
  \texttt{research@kaiko.ai}
}

\begin{document}

\maketitle
\begin{abstract}
We present \themodel, a 122B-parameter assistant for healthcare professionals that rivals frontier models. Across nine medical benchmarks, seven of them public, \themodel scores 72.9 on average, up from 64.4 for its base model, Qwen3.5-122B, and within 1.4 points of GPT-6.1 Sol, the highest-scoring model in our evaluation. \themodel has the highest mean score among the open-weight medical models we evaluate, including one several times its size. On MEDEC, NOHARM, AgentClinic and SCT-Public, it scores highest of all models evaluated. Its estimated serving cost per token is about one-fifteenth of the API price for GPT-6.1 Sol. To obtain a reliable training signal for the complex, open-ended work of healthcare professionals, we develop a pipeline that turns simulated patient records, clinical guidelines and existing datasets into automatically scored tasks. Together with healthcare professionals, we design 53 task families with more than 500,000 distinct tasks. They range from calculating a risk score and drafting a clinical note to flagging an unsafe dose unprompted and reasoning over the full record of a patient. We train \themodel on these tasks over eight rounds of agentic reinforcement learning, interleaved with policy distillation.
\end{abstract}

\section{Introduction}

A model's behaviour is largely determined in post-training~\citep{zhao2026posttraining}. Current frontier models are post-trained primarily as general-purpose assistants for consumers and for domains such as coding and mathematics, in which the correctness of a result can be verified programmatically~\citep{alphaevolve,arcprize2025,aisafetyreport2026,metrhorizon}. In medicine, a seemingly correct recommendation can cause harm if it relies on findings that the model assumes rather than verifies~\citep{noharm,clindetbench,mediq}. Rewarding correct answers is therefore not enough when post-training an assistant for healthcare professionals (HCPs). The rewards must also cover grounding in the record, asking for missing information, and stating uncertainty.

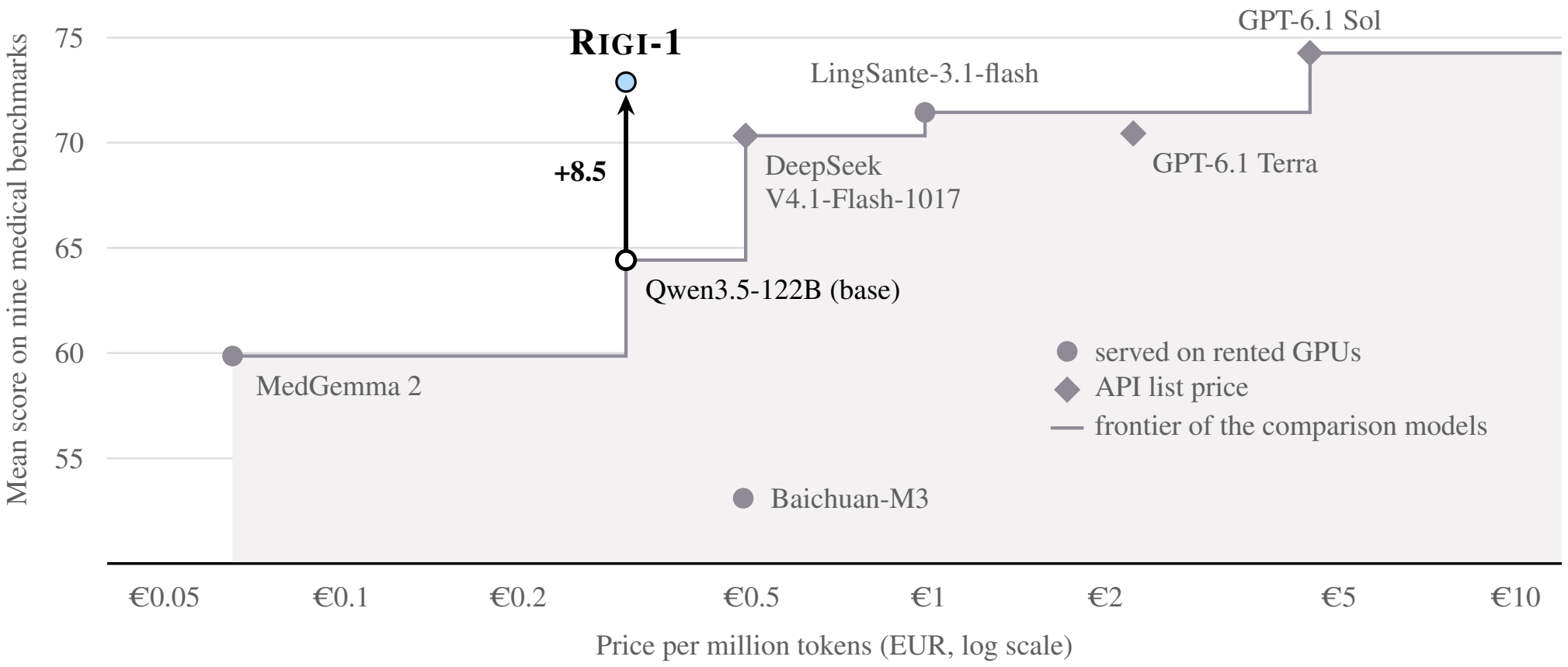
\begin{figure}
    \centering
    \begin{tikzpicture}
    \begin{axis}[rigi axis, width=\linewidth, height=6.6cm,
        xmode=log, xmin=0.04, xmax=12, ymin=50, ymax=78,
        xtick={0.05,0.1,0.2,0.5,1,2,5,10}, xticklabels={\texteuro0.05,\texteuro0.1,\texteuro0.2,\texteuro0.5,\texteuro1,\texteuro2,\texteuro5,\texteuro10},
        ytick={55,60,65,70,75},
        xlabel={Price per million tokens (EUR, log scale)}, ylabel={Mean score on nine medical benchmarks}]
        \addplot[draw=none, fill=kBand] coordinates {(0.0654,50.00) (0.0654,59.86) (0.3059,59.86) (0.3059,64.42) (0.4891,64.42) (0.4891,70.33) (0.9881,70.33) (0.9881,71.44) (4.472,71.44) (4.472,74.26) (12,74.26) (12,50.00)};
        \addplot[draw=kGrey, line width=0.8pt] coordinates {(0.0654,59.86) (0.3059,59.86) (0.3059,64.42) (0.4891,64.42) (0.4891,70.33) (0.9881,70.33) (0.9881,71.44) (4.472,71.44) (4.472,74.26) (12,74.26)};
        \draw[black, line width=0.6pt] (rel axis cs:0,0) -- (rel axis cs:1,0);
        \draw[gain, -{Stealth[length=5pt, width=4.2pt]}, shorten <=2.6pt, shorten >=3pt] (axis cs:0.3059,64.42) -- (axis cs:0.3059,72.88);
        \node[pval, anchor=east, xshift=-3pt] at (axis cs:0.3059,68.65) {+8.5};
        \node[base mark] at (axis cs:0.3059,64.42) {};
        \node[plab, anchor=north west, xshift=3pt, yshift=-3pt, text=black] at (axis cs:0.3059,64.42) {Qwen3.5-122B (base)};
        \node[api mark] at (axis cs:0.4891,70.33) {};
        \node[plab, anchor=north west, xshift=3pt, yshift=-3pt, align=left] at (axis cs:0.4891,70.33) {DeepSeek\\V4.1-Flash-1017};
        \node[api mark] at (axis cs:4.472,74.26) {};
        \node[plab, anchor=south, xshift=0pt, yshift=4pt] at (axis cs:4.472,74.26) {GPT-6.1 Sol};
        \node[api mark] at (axis cs:2.236,70.44) {};
        \node[plab, anchor=north west, xshift=3pt, yshift=-3pt] at (axis cs:2.236,70.44) {GPT-6.1 Terra};
        \node[other mark] at (axis cs:0.4845,53.10) {};
        \node[plab, anchor=west, xshift=5pt, yshift=0pt] at (axis cs:0.4845,53.10) {Baichuan-M3};
        \node[other mark] at (axis cs:0.9881,71.44) {};
        \node[plab, anchor=south, xshift=0pt, yshift=4pt] at (axis cs:0.9881,71.44) {LingSante-3.1-flash};
        \node[other mark] at (axis cs:0.0654,59.86) {};
        \node[plab, anchor=north west, xshift=4pt, yshift=-3pt] at (axis cs:0.0654,59.86) {MedGemma 2};
        \node[rigi mark] at (axis cs:0.3059,72.88) {};
        \node[font=\footnotesize\bfseries, anchor=south, xshift=0pt, yshift=3pt] at (axis cs:0.3059,72.88) {\themodel};
        \node[other mark] at (rel axis cs:0.66,0.36) {};
        \node[plab, anchor=west, xshift=5pt] at (rel axis cs:0.66,0.36) {served on rented GPUs};
        \node[api mark] at (rel axis cs:0.66,0.295) {};
        \node[plab, anchor=west, xshift=5pt] at (rel axis cs:0.66,0.295) {API list price};
        \draw[draw=kGrey, line width=0.8pt] ([xshift=-4pt]rel axis cs:0.66,0.23) -- ([xshift=4pt]rel axis cs:0.66,0.23);
        \node[plab, anchor=west, xshift=5pt] at (rel axis cs:0.66,0.23) {frontier of the comparison models};
    \end{axis}
    \end{tikzpicture}
    \caption{Score and serving cost for \themodel and the comparison models. The vertical axis shows the mean score across nine medical benchmarks: HealthBench Professional (length-adjusted score), NOHARM, AgentClinic, MEDEC, SCT-Public, MedCalc-Bench, MedXpertQA, KaikoBench, and first consultation preparation. The horizontal axis shows the price per million tokens in EUR, as a 3:1 blend of the input and output price, on a logarithmic scale. \themodel, its base model and the open-weight medical models are priced at GPU rental rates, and the GPT-6.1 models and DeepSeek V4.1-Flash-1017 at the list price of their API.  All prices are as of December 2026.}
    \label{fig:bench-highlights}
\end{figure}

Additionally, healthcare is local: guidelines are issued at national and institutional levels, care is documented in the local language, and products that assist HCPs in Europe are subject to European regulations such as GDPR~\citep{gdpr} and MDR~\citep{mdr}. However, the most capable models are currently trained by a small number of providers outside Europe~\citep{epoch2025largescale}. European healthcare thus depends on models that are neither adapted to local practice~\citep{bazerbachi2026culturalbias,cpgbench} nor developed with these requirements in mind.

This dependence need not persist: open-weight models now approach frontier models in general capabilities~\citep[e.g.,][]{deepseekv41,kimik3,kimik31pro,qwen35}, creating an opportunity to develop specialised medical models without undertaking frontier-scale pre-training. Post-training can then focus on the behavioural requirements of clinical work and adapting the model to local guidelines, language, and regulations. A model specialised in this way can also be substantially smaller than a general-purpose frontier model, reducing serving costs and shortening the cycle from a new requirement to a deployed model.

Post-training requires environments in which the model can receive reliable feedback. Prior work has built such environments for clinical workflows~\citep{amie,medagentbench,baichuanm2,diagagent,residencyrl}, but they are hard to scale: patient records cannot be shared, HCP judgements are costly to obtain, and tasks must reflect local workflows while still training capabilities that transfer across institutions.

Here we present \themodel and the framework we developed to specialise open-weight foundation models for HCP work. Concretely, we make the following contributions:

\textbf{A medical assistant that rivals frontier models.} We post-train \themodel from the open-weight model Qwen3.5-122B~\citep{qwen35}, raising its mean score across nine medical benchmarks from 64.4 to 72.9 while retaining its general capabilities. The largest gains are in correcting errors in clinical texts (MEDEC~\citep{medec}, +24.1 points) and answering clinicians' questions (HealthBench Professional~\citep{healthbenchpro}, +20.9 points). \themodel scores within 1.4 points of GPT-6.1 Sol~\citep{gpt61sol}, at an estimated serving cost per token of about one-fifteenth of its API price (\autoref{fig:bench-highlights}), and outperforms it on MEDEC and AgentClinic~\citep{agentclinic}. It also achieves a higher mean score than all three open-weight medical models we evaluate, including one 4.6 times its size (\autoref{sec:results}).

\textbf{A scalable framework for generating and verifying clinical tasks.} Our framework turns simulated patient records, clinical guidelines, existing datasets and curated workflows into automatically scored training tasks. One component is \emph{synthr}, a simulator in which patients and HCPs interact across healthcare organisations along care pathways. The simulation preserves a record of the ground truth, regardless of what was documented. We use this and other sources of privileged information to construct tasks together with their scoring criteria. Each task can be presented with varying instructions, tools and workspace configurations. Together with HCPs, we develop 53 task families with more than 500,000 distinct tasks, covering clinical reasoning, documentation, information retrieval and the application of medical guidelines (\autoref{section-data}). A task is a request to the model together with the reference against which its response is scored. A task family comprises all tasks that are generated and scored in the same way.

\textbf{Hill-climbing for medical specialisation.} Following MAI-Thinking-1~\citep{maithinking1}, we train \themodel over eight rounds of agentic reinforcement learning (RL), periodically distilling the resulting policy back into the base model (\autoref{fig:training-highlights}). Between rounds, we identify gaps in the model's capabilities, introduce new task families and refine existing rewards through rollout inspection and adversarial testing. In this way, we progressively improve both the model and its learning environments (\autoref{section-training} and \autoref{section-data}).

\section{Related work}
\paragraph{Post-training} The post-training of current frontier models combines supervised fine-tuning (SFT), RL in synthesised environments and distillation~\citep{maithinking1,kimik3,deepseekv41,rufusair}. The optimisation is largely standard across these reports, using rewards from programmatic verifiers where results can be checked and, otherwise, from rubric-based judges~\citep{rubricsasrewards}. Gains are attributed primarily to the scale, diversity and verifiability of the tasks and environments~\citep{deepseekv41,qwen3codernext}. As a consequence, the same procedure can be used to specialise a model for one domain, given domain-specific environments. For example, Composer 2 is trained for software engineering in the harness of the product in which it is deployed~\citep{composer2}, and comparable work exists for finance~\citep{qianfanhuijin}. \themodel applies this procedure to HCP work. Its training consolidates the progress of RL by distillation between rounds~\citep{maithinking1,deepseekv41} and uses the harness in which it is deployed.

\paragraph{Medical models} RL-based post-training has also been applied to medical models. Baichuan-M2 and Baichuan-M3~\citep{baichuanm2,baichuanm3} are trained with a patient simulator and verifiers based on rubrics and fact-checking against guidelines, across consultation, medical question answering, and general tasks. ResidencyRL~\citep{residencyrl} trains Gemini 3.5 Flash on simulated telehealth encounters, and DiagAgent~\citep{diagagent} trains the diagnostic work-up within a model of examination results that is learned from health records. Cura 1T~\citep{cura1t} adapts the open-weight model Kimi-K2.6 with low-rank adapters\footnote{Stated in the first version of the Cura 1T report.} trained on data synthesised from failures on healthcare benchmarks. LingSante-3.1-flash~\citep{lingsante31flash} intervenes earlier in the pipeline: it continues pre-training of the general model Ling-3.1-flash on medical corpora and tool-use trajectories, and then applies supervised fine-tuning, task-specific RL, and on-policy distillation from several teachers. MedGemma 2~\citep{medgemma2} is post-trained from Gemma 4 on medical text, images, health records, and tool-use trajectories. AMIE~\citep{amie}, an earlier model, is fine-tuned on real and self-play consultation dialogues. These models are evaluated on simulated consultations and on rubric-graded benchmarks such as HealthBench~\citep{healthbench,healthbenchpro}. \themodel shares the approach of these works. It differs in its emphasis on HCP tasks, such as applying guidelines to a patient case, clinical documentation, and retrieving information from patient records, and, in contrast to Cura 1T, trains the weights of the base model directly.

\section{Training}
\label{section-training}
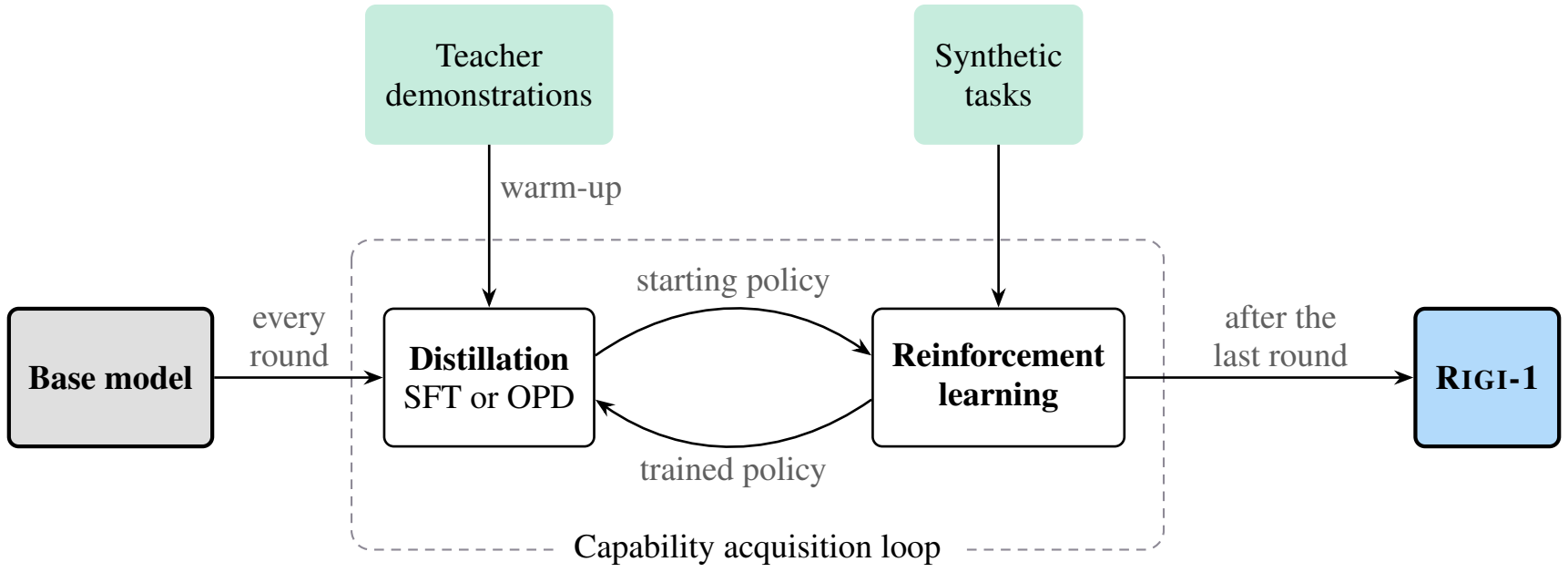
\begin{figure}[t]
    \centering
    \begin{tikzpicture}[font=\scriptsize]
        \node[highlight, fill=kRule] (base) at (0,0) {\textbf{Base model}};
        \node[proc] (dist) at (2.75,0) {\textbf{Distillation}\\SFT or OPD};
        \node[proc] (rl) at (6.45,0) {\textbf{Reinforcement}\\\textbf{learning}};
        \node[highlight] (out) at (10.0,0) {\textbf{\themodel}};

        \node[art] (demo) at (2.75,2.2) {Teacher\\demonstrations};
        \node[art] (task) at (6.45,2.2) {Synthetic\\tasks};

        \draw[stage] (1.75,1.0) rectangle (7.65,-1.25);
        \node[stagelab] at (4.7,-1.25) {Capability acquisition loop};

        \draw[arr] (base) -- (dist);
        \node[lab, above] at (1.3,0) {every\\round};
        \draw[arr] (rl) -- (out);
        \node[lab, above] at (8.5,0) {after the\\last round};

        \draw[arr] (demo) -- node[lab, right, pos=0.3] {warm-up} (dist);
        \draw[arr] (task) -- (rl);

        \draw[arr] ([yshift=1.6mm]dist.east) to[bend left=35]
            node[lab, above] {starting policy} ([yshift=1.6mm]rl.west);
        \draw[arr] ([yshift=-1.6mm]rl.west) to[bend left=35]
            node[lab, below] {trained policy} ([yshift=-1.6mm]dist.east);
    \end{tikzpicture}
    \caption{Training pipeline of \themodel. After a warm-up by SFT on teacher demonstrations, the capability acquisition loop alternates between RL on synthetic tasks and distillation of the trained policy into the base model (by SFT on stored rollouts or OPD with the trained policy as teacher). 
    }
    \label{fig:training-highlights}
\end{figure}

\themodel is initialised from Qwen3.5-122B~\citep{qwen35} and trained in eight rounds that alternate reinforcement learning (RL) on synthetic tasks with distillation of the trained policy into the base model (\autoref{fig:training-highlights}). A short warm-up on teacher demonstrations provides the starting checkpoint of the first round.

For the warm-up, we used multiple teachers including DeepSeek V4~\citep{deepseekv4} and DeepSeek V4.1-Flash~\citep{deepseekv41} to solve a small subset of tasks from our collection, and keep only the traces that pass the task-specific quality gates. We then run a short SFT round (about one epoch) on this small, high-quality set of teacher demonstrations (2B tokens) to kickstart learning.

In each round, we apply RL on a large, diverse set of synthetic clinical tasks (see \autoref{section-data} for more details). We solve the tasks in different harnesses, as described in \autoref{section-kaiko-harness}, in differently configured sandboxes, with and without tool access. Solutions are rated with verifiable rewards where possible, and rubric-based rewards otherwise. Following MAI-Thinking-1~\citep{maithinking1}, we periodically reset RL for a round of policy distillation, which was shown to stabilise training, break through reward saturation, and enable continued learning. Each round runs about 200 RL steps with a batch size of 1,536 rollouts (\autoref{section-training-rl}). The first round starts from the checkpoint after teacher warm-up. Each following round starts from a checkpoint in which the previous round's policy is distilled into the base model (\autoref{section-training-distillation}), by SFT or on-policy distillation (OPD)~\citep{agarwal2024onpolicy,lu2025opd}.

\themodel is the checkpoint at the end of the last RL round. We tested two other stages that are not part of the final recipe. A final direct preference optimisation (DPO) stage~\citep{dpo_2023} had limited impact on the final results (\autoref{app:training-finalrefinement}), and continued pre-training of the base model on medical data added knowledge that had no measurable impact on the benchmarks after fine-tuning (\autoref{app:cpt}).

\subsection{Agent harnesses}
\label{section-kaiko-harness}
To optimise the model for production deployment, we run rollouts directly inside the Kaiko harness. To avoid over-fitting to a single harness, we also run rollouts in a second, minimal tool-calling harness. Both run in the same batch through Uni-agent~\citep{uniagent}. Each prompt is assigned randomly to one of the harnesses (20\% Kaiko, 80\% minimal) and all rollouts in one group use the same harness. The minimal harness takes the larger share so that the model learns the tasks themselves and stays independent of any one version of the production harness, which keeps evolving. Because the two harnesses are similar and assignment is per prompt, the Kaiko share still covers a broad range of prompts throughout training; in practice, 20\% was sufficient to retain performance in the Kaiko harness.

\paragraph{Uni-agent}
Uni-agent is a framework for training agents on long-horizon tasks, built on verl (Volcano Engine Reinforcement Learning for LLMs)~\citep{verl}. Harnesses reach the policy through a Uni-agent Gateway, which exposes an OpenAI-compatible chat endpoint, so the harnesses are text-in-text-out. The Gateway itself works on tokens: it applies the chat template, tokenises the requests, generates with vLLM~\citep{vllm}, and decodes and parses the reply. It records the prompt token IDs, the sampled token IDs and their log-probabilities, and passes them to the trainer as-is. This avoids re-tokenising decoded text, which does not always reproduce the sampled tokens and is a known source of mismatch between training and inference.

\paragraph{Workspace and tools}
Each episode has its own workspace, a file system populated from a task sample with documents such as guidelines or synthetic patient case files. Both harnesses use the product's tools: file-system operations (list, glob, grep, read, write, edit, move, delete), a document reader for parsed documents such as PDFs, workspace search for large document collections, a calculator, as well as web and page search through a third-party provider. Files relevant to scoring, including model-written ones, are passed to the scorer.

In both harnesses tool calls are parsed strictly: only from the text after the reasoning block, as in serving, so a turn with a malformed reasoning block calls no tool.

\paragraph{Turn limit}
During training, episodes are capped at 20 assistant turns. Before the last turn, both harnesses add the instruction \emph{``This is the last turn, there can be no more tool calls. Please make your final analysis and provide your final answer, in the format specified in the prompt.''} Tool definitions stay in the prompt so the earlier turns remain a prefix of the episode and stay trainable. A tool call on the last turn would end the episode without an answer, which receives zero rewards. In some multi-turn tasks, user turns are inserted between assistant turns, either scripted or played by an LLM.

\subsection{Reinforcement learning} 
\label{section-training-rl}
We use GRPO~\citep{grpo}, implemented in verl~\citep{verl}. Furthermore, we use a DAPO-like~\citep{dapo} configuration where we discard rollout groups that carry little to no learning signal. More precisely, we discard a rollout group whenever the standard deviation of its rewards is $0.1$ or lower. We use the ratio of kept to dropped groups to adapt task sampling during training. Tasks whose groups are mostly dropped for low reward variance, because the current model either always solves them or never does, are down-weighted. Tasks whose groups show high reward variance are up-weighted. This keeps the training data matched to the model's current ability as it improves. During training, we increase sample diversity in two ways: harness sampling (\autoref{section-kaiko-harness}) and task sampling, in which the system prompt, user prompt and other task parameters are randomly sampled for each task (\autoref{section-data-scenes}).

\paragraph{Asynchronous RL}
Rollouts can take up to 20 model turns and 133k tokens, and their length varies widely by task. We therefore generate and optimise concurrently on separate GPUs. During training, we sample with temperature $1.05$, top-$k$ $20$, and top-$p$ $0.98$, close to inference settings and, importantly, avoiding the sampling of low-probability tail tokens. The inference engine generates rollouts continuously, with up to two batches of prompts in flight. A training step consumes 96 prompts, each with 16 rollouts, across four optimiser updates, after which the new weights are synchronised to the inference engine. Generations in flight are interrupted and continue on the new weights from the tokens generated so far; the KV cache is recomputed so no generated tokens are discarded. Of the 48 GPUs of an RL job, 16 are used for the trainer, 24 generate rollouts, and 8 serve the LLM judge and the user simulator.

\paragraph{Length penalties}
The amount of reasoning and tool use required to solve a task varies considerably. Following MiMo-V2.6~\citep{mimo-v2.6}, we therefore penalise excessively long rollouts in a group-relative fashion. To allow exploration on difficult tasks while penalising nearly solved ones, we scale the penalty with the proportion of successful rollouts. Additionally, we apply a linearly increasing penalty for rollouts approaching the context limit, following DAPO~\citep{dapo}. In \autoref{sec:rl-details}, we detail the formulation.

\paragraph{Dense reward penalties}
We occasionally observed foreign characters and garbled words in rollouts, ranging from undesired translated words to fully collapsed rollouts, coinciding with spikes in entropy and KL divergence. In some runs, the KL divergence returned to normal and training continued; in others, it did not recover and training collapsed.
To discourage the generation of unexpected characters, we initially penalised the entire rollouts containing characters whose script was absent from the initial prompt, task definition, and tool outputs. Although successful in reducing the occurrence of foreign characters, we observed more frequent training collapse. 

To avoid penalising well-formed tokens preceding a collapse, we instead choose to apply a \emph{dense}, token-level penalty to the offending tokens only. If disallowed characters from three or more scripts occur within a short span, we treat the rollout as collapsed, zero its regular advantages and penalise only the tokens at the onset of the collapse. We apply similar token-level penalties to garbled words in Latin script and incorrectly formatted citations.

\paragraph{Training-inference mismatch} The mismatch between the training and inference engines is a known source of instability~\citep{yao2025offpolicy, qi2025fp16, qwen2025stabilizing}. We use bypass mode: we do not recompute the old-policy log-probabilities between PPO steps~\citep{ppo} and use those of the rollout engine instead. The ratio $\pi_\theta / \pi_{\text{rollout}}$ then serves as a token-level importance-sampling ratio. We clip the ratio to $[0.8, 1.28]$ and, for tokens with a negative advantage, bound it at $2$ (dual clip). In addition, we use R3 routing-replay~\citep{r3} and top-$k$ sampling-mask replay~\citep{deepseekv32}. We sample with top-$k=20$ and top-$p=0.98$, and the trainer normalises its log probabilities over the same truncated support as the rollout engine. Finally, we mask tokens whose ratio falls outside $[0.5, 2]$ from the gradient to avoid large mismatches. For stability, we also freeze the MoE router throughout training; further details are in \autoref{sec:rl-details}.

\subsection{Policy distillation}
\label{section-training-distillation}
Between RL rounds, we consolidate the progress through policy distillation, inspired by the hill-climbing approach from MAI-Thinking-1~\citep{maithinking1}. The consolidation phase is meant to stabilise training and enable continued learning by breaking reward saturation. It creates a loose coupling between training stages, allowing different teams to work on them independently, and makes it cheap to swap out the base model. 

Each round of distillation starts from the base model and distils the latest policy into it using SFT or OPD. Rounds 1 to 5 start from an SFT checkpoint and rounds 6 to 8 from an OPD checkpoint. Round 1 has no earlier policy to distil, so its checkpoint is the warm-up, trained on teacher demonstrations alone.

\paragraph{Supervised fine-tuning} We apply rejection sampling fine-tuning~\citep{star,restem} on rollouts saved during RL. We select SFT data from these rollouts, keeping only those with a reward above 0.8, and cap the number of rollouts per prompt to keep the data diverse. We also add traces from the teacher model for new tasks that the student has not yet seen in the RL stage, since the task pool is updated continuously, and for tasks the student struggled to learn during RL. The SFT stage therefore serves two purposes: it distils the teacher's behaviour on tasks the student has not mastered, and it consolidates what the student learned in RL before RL resumes. We upsample a few tasks on which RL gained the most and downsample very long ones so that they do not dominate the training loss. While the pool initially accumulated rollouts from all previous RL rounds, we found that rollouts from the last one or two rounds suffice to largely recover the latest policy's performance.

We apply SFT for 1--3 epochs with a global batch size of 32 packed sequences of up to 131{,}072 tokens, a peak learning rate of $2.5\cdot 10^{-6}$ with a linear warm-up over 100 steps and cosine annealing, and the MoE load-balancing loss disabled. The loss is computed on the assistant turns only, including reasoning and tool calls.

\paragraph{On-policy distillation} In the later rounds, we apply OPD instead of SFT, where the teacher is the best checkpoint of the previous RL round, and the student starts from the base model. Compared with SFT on the stored rollouts, OPD recovers more of the latest policy's performance. It also yields better results on tasks and benchmarks after the same number of subsequent RL steps, consistent with recent findings that OPD provides a better initialisation for RL than SFT~\citep{li2026sequential,acikgoz2026synergy,dong2026rlstarts}.

We use a standard OPD approach with a sampled, reverse KL reward. For each token $a_t$ that the student ($\pi_\theta$) samples in context $s_t$, we compute $k_t = \log \pi_\theta(a_t \mid s_t) - \log \pi_T(a_t \mid s_t)$ and use $-k_t$ as its advantage, which minimises the reverse KL divergence on the student's rollouts. We compute task rewards for monitoring only, as adding them to the loss made no significant difference within our training budget; therefore, neither the length penalties nor the dense token penalties apply. Rollouts marked as collapsed (\autoref{section-training-rl}) are removed from the batch. We also do not apply the adaptive sampling used in RL, as it had no measurable effect on final performance.

The student generates rollouts in the same harnesses and on the same data mixture as RL, including random sampling of system prompts, user prompts, and task parameters. The teacher prefills each finished student trajectory once and returns the log-probability per student token. Only model-generated tokens enter the loss; system and user prompts, tool outputs and user-simulator turns are masked. The student samples with the same top-$k$ $20$ and top-$p$ $0.98$ as in RL, but at temperature $1.0$ instead of $1.05$. The teacher scores the student's tokens at temperature $1.0$ over the full vocabulary, without top-$k$ or top-$p$ truncation. As in RL, the student's log-probabilities are renormalised over the tokens retained by top-$k$ and top-$p$ while the teacher's cover the full vocabulary. This adds a small offset to $k_t$ of $-\log m_t$ where $m_t$ is the retained probability mass (about $0.02$ per token at top-$p$ $0.98$), which does not affect the expected gradient because it is the same for every token that can be sampled at a position. 

The learning rate, PPO clip range, bypass mode with the rollout-to-trainer ratio as importance weight, R3 routing replay and the frozen router are the same as in RL. Two settings differ for the distillation term. The token-level rejection mask on ratios outside $[0.5, 2]$ is not applied, and the dual-clip bound on negative advantages is $3$ instead of $2$. The learning-rate warm-up spans 10 steps, and training runs for 50 steps (100 after round 6). Of the GPUs of an OPD job, 16 are used for the trainer, 12 generate student rollouts, and 4 serve the teacher (two replicas), plus the node serving the LLM judge and the user simulator.

\subsection{Infrastructure}
We use two software stacks for training. RL and OPD run on verl~\citep{verl}, with Megatron~\citep{megatron} as the training backend and vLLM~\citep{vllm} as the inference engine. SFT and DPO run on Megatron-Bridge~\citep{megatronbridge} with Megatron-Energon for data loading. The stages are connected only through their outputs, i.e., checkpoints in a common format and the rollouts stored during RL, so that either stack can be changed without affecting the other.

The training stages use between 32 and 48 NVIDIA B300 GPUs. Most compute goes into RL, primarily rollout generation. All stages of the final recipe support sequences of up to about 130k tokens. The trainer splits the model across GPUs with tensor (TP), pipeline (PP) and expert parallelism (EP) and each sequence with context parallelism (CP). RL and OPD generate rollouts asynchronously during training, reserving part of their GPUs for inference, whereas SFT and DPO read stored rollouts and use all of their GPUs for training. \autoref{tab:training-setup} in \autoref{app:training} lists the configuration of each stage.

\paragraph{Fault tolerance}
We set up training to catch failures early and to handle them without stopping the run. Each new dataset version is loaded through the trainer's data pipeline before a run adopts it, and a canary benchmarks the assigned GPUs, interconnect, and storage before training starts and periodically during training. During RL, a rollout the judge fails to score does not receive zero reward; it is treated as invalid and excluded from the group update, and a group with too few valid rollouts is replaced with a newly sampled prompt. Updates with non-finite gradients are skipped.

\section{Data}
\label{section-data}
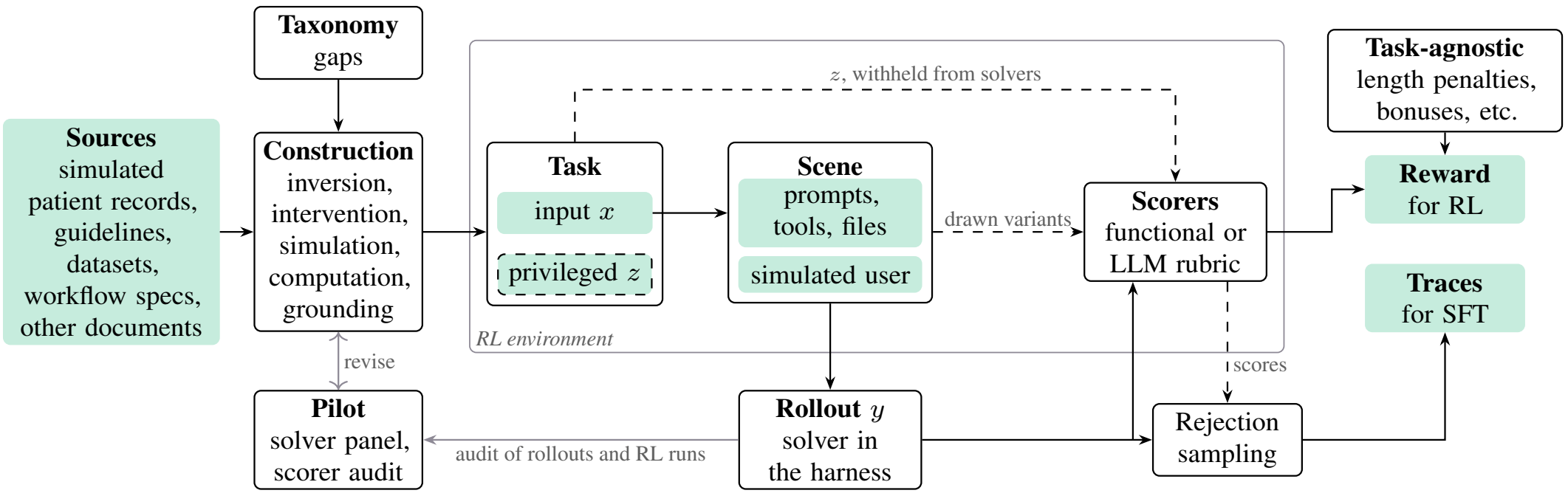
\begin{figure}[t]
    \centering
    \resizebox{\linewidth}{!}{%
    \begin{tikzpicture}[datafig]

        \node[art, text width=2.1cm] (inp) at (0.1,-3.75) {\textbf{Sources}\\simulated patient records,\\guidelines, datasets,\\workflow specs,\\other documents};
        \node[proc] (tax) at (2.5,-1.75) {\textbf{Taxonomy}\\gaps};
        \node[proc] (con) at (2.5,-3.75) {\textbf{Construction}\\inversion,\\intervention,\\simulation,\\computation,\\grounding};
        \node[proc] (pil) at (2.5,-5.95) {\textbf{Pilot}\\solver panel,\\scorer audit};

        \node[inner sep=1pt] (tt) at (5.0,-3.05) {\textbf{Task}};
        \node[art, text width=1.45cm] (tx) at (5.0,-3.55) {input $x$};
        \node[art, text width=1.45cm, draw=black, dashed] (tz) at (5.0,-4.2) {privileged $z$};
        \begin{scope}[on background layer]
            \node[frame, fit=(tt)(tx)(tz)] (tsk) {};
        \end{scope}

        \node[inner sep=1pt] (st) at (7.7,-3.05) {\textbf{Scene}};
        \node[art, text width=1.75cm] (sa) at (7.7,-3.55) {prompts, tools, files};
        \node[art, text width=1.75cm] (su) at (7.7,-4.2) {simulated user};
        \begin{scope}[on background layer]
            \node[frame, fit=(st)(sa)(su)] (sce) {};
        \end{scope}

        \node[proc, text width=1.75cm] (sco) at (11.35,-3.75) {\textbf{Scorers}\\functional or\\LLM rubric};

        \coordinate (envt) at (7.7,-1.9);
        \coordinate (envb) at (7.7,-4.85);
        \begin{scope}[on background layer]
            \node[grp, fit=(tsk)(sce)(sco)(envt)(envb), inner sep=5pt] (env) {};
        \end{scope}
        \node[glab, anchor=south west] at (env.south west) {RL environment};

        \node[proc, text width=1.75cm] (rol) at (7.7,-5.95) {\textbf{Rollout} $y$\\solver in\\the harness};
        \node[proc, text width=1.4cm] (flt) at (11.9,-5.95) {Rejection\\{sampling}};  

        \node[proc, text width=2.3cm] (int) at (14.2,-2.15) {\textbf{Task-agnostic}\\length penalties,\\bonuses, etc.};
        \node[art, text width=1.5cm] (rew) at (14.2,-3.3) {\textbf{Reward}\\for RL};
        \node[art, text width=1.5cm] (trc) at (14.2,-4.45) {\textbf{Traces}\\for SFT};

        \draw[arr] (inp) -- (con);
        \draw[arr] (tax) -- (con);
        \draw[fb, <->] (con) -- node[lab, right] {revise} (pil);
        \draw[arr] (con) -- (con -| tsk.west);
        \draw[arr] (tx) -- (tx -| sce.west);
        \draw[dsh] (sce.east |- sco) -- node[lab, above] {drawn variants} (sco.west);
        \draw[dsh] (tsk.north) -- ++(0,0.55) -| node[lab, above, pos=0.3] {$z$, withheld from solvers} (sco.north);
        \draw[arr] (sce.south) -- (rol.north);
        \coordinate (ry) at ($(sco.south)+(-0.45,0)$);
        \draw[arr] (rol.east) -- (flt.west);
        \draw[arr] (ry |- rol) -- (ry);
        \draw[dsh] (sco.south -| flt) -- node[lab, right, pos=0.7] {scores} (flt.north);
        \draw[arr] (flt.east) -| (trc.south);
        \draw[arr] (sco.east) -| ($(rew.west)+(-0.35,0)$) -- (rew.west);
        \draw[arr] (int) -- (rew);
        \draw[fb] (rol.west) -- node[lab, below] {audit of rollouts and RL runs} (pil.east);
    \end{tikzpicture}}
    \caption{Generation of tasks and their use in training. A task is constructed as an input $x$ and privileged information $z$ (\autoref{tab:data-examples}). A scene draws one variant per dimension, e.g., prompts, tools and files, and may add a simulated user. Task, scene and scorers form the RL environment. A solver, \themodel{} during RL or a teacher model when generating SFT data, acts in the scene and produces a rollout $y$. Only the scorers receive $z$; they compare it with $y$, taking the drawn variants into account. Their scores and task-agnostic terms, such as length penalties and bonuses, compose the reward, and rollouts that pass the scorers become SFT traces. Each task family is piloted with a panel of solver models before training, and rollouts and RL runs are audited to revise tasks and scorers. Mint boxes are data, outlined boxes are steps, and grey arrows are quality-control loops.}
    \label{fig:data-tasks}
\end{figure}

\themodel is trained as an agent on synthetic tasks that mirror the work of HCPs, e.g., answering questions on a patient record, drafting documents, and asking for missing information before applying a guideline. The pipeline is not limited to clinical tasks: a few task families use non-clinical sources, e.g., financial filings and scientific papers, to train general skills such as tool use and instruction following. All tasks come from one pipeline (\autoref{fig:data-tasks}). Some tasks require the record of a patient's care over time. For these, we first generate synthetic records with a simulator that plays out a patient's care step by step (\autoref{section-data-records}). Other tasks are built on patient cases written by an LLM, on clinical guidelines or on existing datasets (\autoref{section-data-tasks}).

Each task is posed in many variants, e.g., with different instruction styles and tools (\autoref{section-data-scenes}), and the responses are scored by task-specific scorers. A task family comprises all tasks of one kind, e.g., listing what changed since a patient's previous visit, which are generated by the same procedure and scored by the same scorer. In total, the pipeline provides more than 500,000 distinct tasks from 53 families, which we develop together with HCPs. The pool grew during training: the first round sampled from 24 families and the last from all 53, as we added families between rounds to close the gaps found in the previous one.

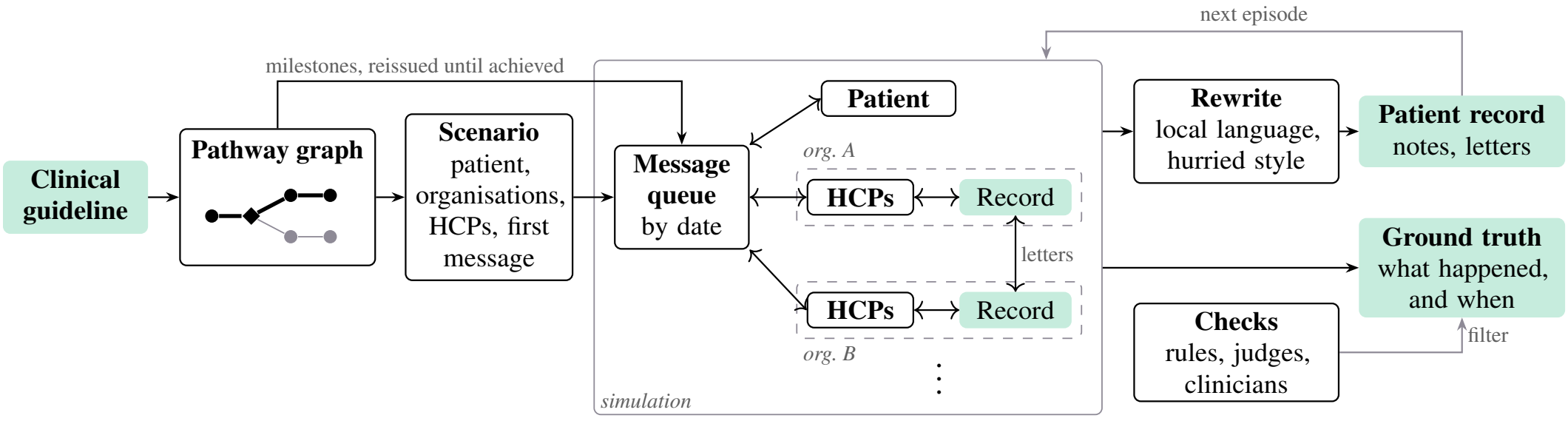
\begin{figure}[t]
    \centering
    \resizebox{\linewidth}{!}{%
    \begin{tikzpicture}[datafig]

        \node[art, text width=1.35cm] (gl) at (0,0) {\textbf{Clinical guideline}};

        \node[proc, text width=1.9cm, minimum height=1.45cm] (pth) at (2.15,0) {};
        \node[inner sep=0pt] at ($(pth.north)+(0,-0.25)$) {\textbf{Pathway graph}};
        \begin{scope}[shift={($(pth.center)+(0,-0.2)$)}]
            \node[dot, sel] (m1) at (-0.70, 0.00) {};
            \node[dec, sel] (m2) at (-0.28, 0.00) {};
            \node[dot, sel] (m3) at ( 0.14, 0.22) {};
            \node[dot]      (n3) at ( 0.14,-0.22) {};
            \node[dot, sel] (m4) at ( 0.56, 0.22) {};
            \node[dot]      (n4) at ( 0.56,-0.22) {};
            \draw[kGrey] (m2) -- (n3) -- (n4);
            \draw[very thick] (m1) -- (m2) -- (m3) -- (m4);
        \end{scope}

        \node[proc] (scn) at (4.4,0) {\textbf{Scenario}\\patient, organisations, HCPs, first message};

        \node[proc, text width=1.25cm] (que) at (6.45,0) {\textbf{Message queue}\\by date};
        \node[proc, text width=1.25cm] (pat) at (8.65,1.05) {\textbf{Patient}};
        \node[proc, text width=0.95cm] (hca) at (8.35,0) {\textbf{HCPs}};
        \node[rec] (rea) at (10.0,0) {Record};
        \node[proc, text width=0.95cm] (hcb) at (8.35,-1.2) {\textbf{HCPs}};
        \node[rec] (reb) at (10.0,-1.2) {Record};
        \begin{scope}[on background layer]
            \node[grp, dashed, inner sep=3pt, fit=(hca)(rea)] (oa) {};
            \node[grp, dashed, inner sep=3pt, fit=(hcb)(reb)] (ob) {};
        \end{scope}
        \node[glab, anchor=south west] at (oa.north west) {org.\ A};
        \node[glab, anchor=north west] (lb) at (ob.south west) {org.\ B};
        \node[inner sep=0pt, font=\normalsize] (more) at ($(ob.south)+(0,-0.32)$) {$\vdots$};
        \draw[arr, <->] (que.north east) -- (pat.west);
        \draw[arr, <->] (que.east) -- (hca.west);
        \draw[arr, <->] (que.south east) -- (hcb.west);
        \draw[arr, <->] (hca) -- (rea);
        \draw[arr, <->] (hcb) -- (reb);
        \draw[arr, <->] (rea.south) -- node[lab, right] {letters} (reb.north);
        \begin{scope}[on background layer]
            \node[grp, fit=(que)(pat)(ob)(oa)(lb)(more), inner sep=6pt] (sim) {};
        \end{scope}
        \node[glab, anchor=south west] at (sim.south west) {simulation};

        \node[proc, text width=2.0cm] (rw) at (12.35,0.7) {\textbf{Rewrite}\\local language,\\hurried style};
        \node[art, text width=2.0cm] (rcd) at (14.75,0.7) {\textbf{Patient record}\\notes, letters};
        \node[art, text width=2.0cm] (gt) at (14.75,-0.75) {\textbf{Ground truth}\\what happened,\\and when};
        \node[proc, text width=2.0cm] (chk) at (12.35,-1.65) {\textbf{Checks}\\rules, judges,\\clinicians};

        \draw[arr] (gl) -- (pth);
        \draw[arr] (pth) -- (scn);
        \draw[arr] (scn) -- (que);
        \draw[arr] (pth.north) -- ++(0,0.5) -| node[lab, above, pos=0.17] {milestones, reissued until achieved} (que.north);
        \draw[arr] (sim.east |- rw) -- (rw);
        \draw[arr] (rw) -- (rcd);
        \draw[arr] (sim.east |- gt) -- (gt);
        \draw[fb] (chk.east) -| node[lab, right, pos=0.75] {filter} (gt.south);
        \draw[fb] (rcd.north) |- node[lab, above, pos=0.75] {next episode} ($(sim.north east)+(-0.6,0.3)$) -- ($(sim.north east)+(-0.6,0)$);
    \end{tikzpicture}}
    \caption{Generation of patient records. A care pathway (bold path in the pathway graph) is sampled from a graph derived from a clinical guideline and simulated event by event; its milestones enter the message queue and are reissued until achieved. HCP agents read and write only their organisation's record, and organisations exchange information only through letters. The documents are rewritten for realism, while the simulation provides the ground truth of what happened to the patient and when. Mint boxes are data, outlined boxes are steps, and grey arrows are quality-control loops.}
    \label{fig:data-records}
\end{figure}

\subsection{Patient simulation}
\label{section-data-records}

Patient records cannot be shared. We therefore developed \textit{synthr}, a simulator that generates patient records by simulating a patient's care pathway across several organisations (\autoref{fig:data-records}). Related approaches generate patient data from models of disease progression~\citep{synthea} or with agents based on LLMs~\citep{agenthospital,patientzero}. Since the care pathway is simulated step by step, we know for every record what happened to the patient and when, independently of how the documents describe it. Answers to a question on a record can therefore be verified (\autoref{section-data-tasks}).

\paragraph{Pathways} To align the simulated care pathways with the standard of care, we derive them from clinical practice guidelines and diagnostic criteria, e.g., the VA/DoD clinical practice guidelines~\citep{vadod_cpg} and the Gold Coast criteria for ALS~\citep{ferullo2024goldcoast}. We convert a guideline into a directed graph whose nodes are milestones, such as a referral, an investigation, or a tumour board, and whose edges link milestones that can follow one another, labelled with the interval between them when available. Milestones with several outgoing edges are decision points at which the pathway branches. We add steps that guidelines leave implicit (e.g., the work-up by the general practitioner before a referral), and audit the graph against the guideline in several rounds. For each synthetic case, we sample one pathway from the graph, i.e., one sequence of milestones from one entry to a terminal milestone in which one option is chosen at each decision point.

\paragraph{Simulation} Given a sampled pathway, we generate a scenario that specifies a patient consistent with the pathway's decision points, the organisations involved, the HCPs at each organisation, and an initial message. A message is a request for one step of care, e.g., a general practitioner appointment or the processing of an incoming letter. The simulation is event-driven: LLM-simulated actors (e.g., the patient and HCPs) receive messages, write record entries and documents in response, and send new messages to other actors via a message queue. As is common in practice, no actor sees the whole record: organisations exchange information only through documents such as referral letters. The milestones of the pathway are placed in the queue as messages, and a simulation agent reissues them until each is achieved. The case thus follows the pathway, while simulated actors write every entry and document. A single simulation yields the record of one episode of care. A completed simulation can be continued with a further episode, e.g., a recurrence or a complication of the condition, which begins after a sampled interval and is appended to the same record. Repeating this yields longitudinal records that span several episodes and grow in size with each iteration.

\paragraph{Quality control of the records} Quality controls are applied at each stage of the pipeline: extracted pathways are verified and reviewed, milestones are judged during simulation, and completed records are checked afterwards by deterministic checks (e.g., duplicated entries and violations of temporal order) and by LLM judges that assess the realism and consistency. LLM-simulated HCPs tend to write complete, well-formed notes in English, whereas HCPs in practice write under time pressure and often in the local language. To further increase realism, we rewrite the HCP-generated documents into the guideline country's language and into the terse style of a hurried HCP, with abbreviations and typos. We calibrate the records against real patient records from partner hospitals; for example, we draw the length of each rewritten note from a distribution fitted to real notes. Patient records themselves are not used for training. In addition, practising clinicians review random samples of the simulated records and rate their realism. We incorporate their feedback into the pipeline and iterate to make the records more realistic and consistent.

\subsection{Tasks}
\label{section-data-tasks}
Since a task can be used for RL only if it can be scored, we construct each as a pair $(x, z)$, where the input $x$ is what the model sees, including the files and tools it can use. The privileged information $z$ is withheld from the model and given to the scorer, which computes the reward $R(y, z)$ of a response $y$. When possible, the scorer checks $y$ against $z$ programmatically (e.g., a calculated value or an extracted field); otherwise, an LLM judge scores the response against a rubric that includes $z$~\citep{rubricsasrewards}. As the judge, we use DeepSeek V4.1-Flash~\citep{deepseekv41}. We set up $z$ during task construction and can hold anything useful for evaluating $y$, including desired behaviour such as asking for missing information, declining a request or pointing out a problem. For example, we remove a key finding from every document in a simulated record and expect the model to flag it. We then pass the finding, the guideline passage that requires it, and the expectation that the model asks for it before answering via $z$. The most common approaches are listed with examples in~\autoref{tab:data-examples}.

The input $x$ is synthesised from several sources. We use simulated records when a task requires a longitudinal record across organisations. For tasks on a single document or a short case, an LLM writes the case directly, e.g., a clinical note whose plan contradicts a guideline recommendation. Other tasks are built on guidelines and drug labels alone.

\begin{table}[t]
    \centering
    \small
    \caption{Common constructions of the privileged information $z$, each with an example.}
    \label{tab:data-examples}
    \rigitable
    \begin{tabular}{@{}>{\raggedright\arraybackslash}p{1.8cm}>{\raggedright\arraybackslash}p{4.7cm}>{\raggedright\arraybackslash}p{6.0cm}@{}}
        \toprule
        Construction & How $z$ is obtained & Example \\
        \midrule
        Inversion & We first generate the answer $z$ and then write the input $x$ from it. & We write down the facts of a case and generate its documents. The model extracts the facts. \\
        \addlinespace[4pt]
        Intervention & We alter the input and record the change in $z$. & We put an unsafe dose into a dictation. Asked only for the note, the model flags the risk. \\
        \addlinespace[4pt]
        Simulation & We read $z$ from the simulation that generated the input. & We simulate a patient over time. The model lists what changed since the previous visit. \\
        \addlinespace[4pt]
        Computation & We compute $z$ from the input. & The model calculates a stroke risk score. \\
        \addlinespace[4pt]
        Grounding & We record in $z$ the evidence from which the answer follows. & The model applies a guideline to a patient, and $z$ holds the deciding passages and findings. \\
        \bottomrule
    \end{tabular}
\end{table}

To decide which tasks to build, we use a taxonomy of HCP work, adapted in part from RCQ Map~\citep{vishwanath2026rcqmap}. It classifies a task by the clinical task, the kind of output, the intent behind the request and whether it concerns an individual patient. Labelling our existing tasks with it shows two kinds of gaps: categories that are under-represented, and categories in which current models perform poorly. In-house clinicians document workflows from their own practice step by step, and we build task families from steps that can be scored automatically. In-house clinicians and external specialists then review task samples on demand, and their feedback has led us to revise or discard tasks that did not match clinical practice.

\paragraph{Scenes}
\label{section-data-scenes}

The same task can be posed in many ways: we vary, e.g., the system prompt, the wording of the request, the available tools, and the layout of the files independently. A scene is one combination of these variants; the number of possible scenes per task is therefore the product of the variants per dimension, from which we sample. We add the drawn variants to $z$ since the expected response can depend on them, e.g., on the requested format.

\themodel is trained partly in the production harness (\autoref{section-kaiko-harness}), and the variation over scenes keeps it from overfitting to one wording or one set of tools. In tasks with several turns, the user is simulated as well and may, e.g., answer questions of the agent, provide further information over the course of the conversation, or challenge an answer. A task, its scene, and its scorer together form an environment: the workspace and tools the model uses, the simulated user, and the reward.

\paragraph{Quality control of tasks and scorers}
\label{section-data-mix}

Each task family is piloted before training. A panel of solver models attempts to solve each task several times, and an independent model audits whether the verdicts of the scorers are too strict or too lenient. Tasks that no solver passes point to defects in the task or in its scorer, and tasks that every solver passes carry little training signal. 

A reward that increases during RL does not imply that the intended behaviour was learnt. We therefore audit each training run: we read its rollouts to identify behaviour changes, let independent LLM agents with access to the scorer's code try to obtain reward without solving the task, and fix any flaws found, re-scoring the stored rollouts to verify each fix.

These audits changed several task families during the training of \themodel. For example, in a family in which the model applies a guideline to a patient case, the reward rose from 0.00 to 0.75 over one RL round. The rollouts showed that the rubric judge credited guideline passages the model had copied from its tool outputs as if the model had applied them to the case: 71\% of replies contained such a passage of 60 or more words, and replies were three times longer than in the pilot. We changed the scorer such that only the model's own text is judged. Re-scored this way, the mean reward of the same rollouts dropped from 0.75 to 0.13. In the next RL round, long copied passages fell to 8\% of replies within 20 steps as they no longer earned reward.

\section{Evaluation setup}
\label{section-evaluation}
\label{section-evaluation-design}

We evaluate how well the medical skills acquired during post-training generalise beyond our training environments, and to what extent \themodel retains the general capabilities of its base model. Medical benchmarks predominantly test examination knowledge rather than the work of HCPs~\citep{bedi2025testing} and many are close to saturation. We therefore prioritise benchmarks that reflect clinical practice and remain difficult for current frontier models. Medical performance is assessed on seven public (\autoref{sec:eval-public}) and two internal benchmarks (\autoref{sec:eval-internal}). To test whether the model retains the general capabilities of its base model, we also evaluate it on three public general-capability benchmarks.

\subsection{Public benchmarks}
\label{sec:eval-public}

\paragraph{Clinical work} HealthBench Professional~\citep{healthbenchpro} evaluates responses to clinicians' requests across 525 physician-written conversations on patient care, documentation, and medical research; we report the benchmark's length-adjusted score (\appref{app:hbp-length}). NOHARM~\citep{noharm} assesses the safety of management plans by measuring potential harm from both inappropriate actions and omissions. We evaluate on its public subset of 330 tasks derived from 30 clinical cases. MEDEC~\citep{medec} tests whether a model can detect and correct errors in  clinical texts. We use the publicly available MS test subset, comprising 597 texts derived from MedQA~\citep{medqa}. 

\paragraph{Knowledge and reasoning} MedXpertQA~\citep{medxpertqa} tests medical knowledge and reasoning through multiple-choice questions from medical licensing and speciality board examinations. Of the 2,450 questions in its text-only subset, we use 2,200 after excluding 250 on osteopathic manipulative medicine, which fall outside the intended scope of \themodel. SCT-Public~\citep{sctpublic} tests clinical judgement under uncertainty on 174 publicly released questions. Given a case vignette, the model rates how a new finding affects a diagnostic or management hypothesis. Each rating is scored by how many experts on a clinical panel gave the same rating. 

\paragraph{Interaction and tools} In AgentClinic~\citep{agentclinic}, the model has up to 20 turns to interview a simulated patient, request examinations, and diagnose. We use the 214 cases of the MedQA-Extended set, with DeepSeek V4.1-Flash simulating both the patient and measurement agent. MedCalc-Bench~\citep{medcalcbench} tests whether the model can perform clinical calculations from patient notes. We evaluate on the 1,100 samples in the test split of MedCalc-Bench-Verified and provide a calculator and a restricted Python interpreter through the MedMarks implementation~\citep{medmarks}.

\paragraph{General capabilities} We evaluate scientific reasoning with GPQA-Diamond~\citep{gpqa} (198 questions), instruction following with IFEval~\citep{ifeval} (541 prompts), and multi-turn tool use with the telecom domain of $\tau^2$-bench~\citep{tau2} (114 tasks).

\subsection{Internal benchmarks}
\label{sec:eval-internal}

Public benchmarks only partially cover the work for which we develop \themodel. Therefore, we complement them with two internal ones which reflect the day-to-day work of HCPs. Separately, as an in-distribution check, we also evaluate \themodel on held-out tasks from the task families used in training.

\paragraph{KaikoBench} This benchmark evaluates how well a model answers clinical requests across 26 specialities and 15 task types. Eighteen contributors from Kaiko and two partner hospitals wrote the conversations using their expertise and workflows. The authors wrote in the language in which they work: more than half of the user turns are in Dutch, about a third are in English, and one conversation is in German. The reference answers are in the language of the conversation. Most of these conversations concern general medical knowledge, information retrieval, summarisation, and cross-document synthesis. The benchmark comprises 136 conversations with 188 assistant turns. Of these conversations, 101 are single-turn conversations, and 35 have up to six turns. In 97 of the 188 turns, the model has access to synthetic or anonymised patient case documents, mostly referral letters and pathology, laboratory and radiology reports. Each assistant response is graded with a rubric that typically has seven criteria, each independently assessed by an LLM judge. The final score is the sum of points for met criteria divided by the total points. 

\paragraph{First consultation preparation} We created an internal benchmark to evaluate first consultation preparation (FCP), a clinical task in which HCPs summarise a patient's referral documents in a fixed structure before a first consultation. For each of 186 synthetic patients, the model receives between 3 and 24 documents (median 7), covering clinical reports, notes, letters and summaries. The documents are generated by an LLM from a structured reference summary and are provided as files in a workspace, which the model reads with file-system and document-reading tools. From these documents, the model generates the summary as a JSON object, citing source document and page per item. The summary is scored recursively against the reference: text values by the cosine similarity of their embeddings, lists by a soft F1 after optimal matching of their items, and objects by the mean score of their fields.

\paragraph{Held-out splits of the training tasks}\label{par:heldout} The source data for each task family are split into training, validation and test sets, and tasks are generated from each set using the same procedure. The test tasks thus measure how well \themodel generalises to unseen examples in each task. We report the mean score across 50 test sets from 35 families; a family can have multiple test sets when it draws on several underlying datasets.

\subsection{Comparison models}
\label{section-evaluation-models}
We compare \themodel with its base model, Qwen3.5-122B-A10B~\citep{qwen35}, to quantify the gains from post-training and to verify that the base model's general capabilities are retained. We also evaluate DeepSeek V4.1-Flash~\citep{deepseekv41}, a larger general-purpose open-weight model. To assess how closely \themodel approaches frontier performance, we compare it with two proprietary frontier models, GPT-6.1 Sol and GPT-6.1 Terra~\citep{gpt61sol,gpt61terra}. Three open-weight medical models spanning a range of sizes serve as further baselines: LingSante-3.1-flash~\citep{lingsante31flash} (560B parameters), Baichuan-M3~\citep{baichuanm3} (235B) and MedGemma 2~\citep{medgemma2} (26B). 

\subsection{Evaluation protocol}
\label{section-evaluation-framework}

To ensure comparability, we evaluate all models under identical conditions, using the same harness, judge, and prompts for each benchmark. We follow the original benchmark protocols wherever possible; deviations and all evaluation settings are documented in \appref{app:eval-settings}.

\paragraph{Judge}\label{par:judge} All LLM-based grading on HealthBench Professional, KaikoBench, NOHARM, AgentClinic and MEDEC uses the same judge for every model, a self-hosted instance of DeepSeek V4.1-Flash. The judge follows the grading procedure of each benchmark: it checks a response against a fixed reference answer or an expert-written rubric. DeepSeek V4.1-Flash is also one of our comparison models and contributed demonstrations to SFT warm-up (\autoref{section-training}). In a control experiment on our training tasks, we graded answers of \themodel's RL policy and of DeepSeek V4.1-Flash with DeepSeek V4.1-Flash and with a second judge model, and the two judges passed the answers of each model at the same rate. We therefore see no evidence that the judge prefers its own answers, or that it rates the answers of the policy that was trained with it higher than an independent judge does. This is consistent with the benchmarks that are scored without a judge, on which \themodel also improves over its base model (first consultation preparation and MedCalc-Bench).

\paragraph{Statistical treatment}\label{par:statistics}
Benchmark scores are noisy due to sampling in the evaluated model, the judge and the simulated counterparts. We therefore repeat the noisiest benchmarks and report the mean (see \appref{app:variance} for more details). 

The scores are averaged over nine runs for  AgentClinic and $\tau^2$-bench and over three runs for HealthBench Professional, KaikoBench, SCT-Public and GPQA-Diamond. With these repeats, the measured standard error of every reported mean is at most 1.0 points; for AgentClinic, it is 0.9 compared with a single-run standard deviation of 2.4. \appref{app:intervals} gives 95\% intervals for the difference between \themodel and each comparison model.

\paragraph{Inference}
\label{section-evaluation-inference}
HCPs will mostly use \themodel agentically, over multiple turns and with access to tools. We therefore run HealthBench Professional, KaikoBench and the first consultation preparation in an agent loop with the tools of our production harness (\autoref{section-kaiko-harness}). The rules for tool use and the tool descriptions are neutral texts written for evaluation and are the same for all models, so that no model is evaluated with the prompts of training. Benchmarks that define their own tools or agent loop (MedCalc-Bench, AgentClinic and $\tau^2$-bench) run in their own harness. Evaluation settings, including the web-search blocklist that prevents answer leakage, are given in \appref{app:eval-settings}.

\section{Results}
\label{sec:results}
From \autoref{tab:results-main}, we can see that \themodel scores higher than its base model in eight of the nine medical benchmarks, raising the mean score from 64.4 to 72.9 (\autoref{fig:bench-highlights}). Only GPT-6.1 Sol obtains a higher mean score (74.3). On four of the seven public medical benchmarks, \themodel achieves the highest score of all evaluated models.

\paragraph{Gains over the base model} On held-out examples from the training task families, the model improves over its base by 18.9 points. On the medical benchmarks, the largest improvements are on procedural clinical work: correcting errors in clinical notes (MEDEC, $+24.1$ points), answering clinicians' questions (HealthBench Professional, $+20.9$), and writing medical consultation recommendations (NOHARM, $+8.6$).  Medical knowledge benchmarks, such as MedXpertQA, show no detectable change. This is expected, as the training tasks target procedural clinical work with tools and documents. With tools available, \themodel gains $+2.3$ points on MedXpertQA (\appref{app:agentic}).

\begin{table}[t]
    \centering
    \footnotesize
    \caption{Results of \themodel, DeepSeek V4.1-Flash-1017, the GPT-6.1 models and three open-weight medical models on 13 internal and public benchmarks. Scores are means over the repeats of a benchmark, and the best score per row is in bold. The small figure after each score of \themodel is its gain over the base model, Qwen3.5-122B. 
    \autoref{tab:results-main-ci} gives the scores of the base model and the 95\% intervals.}
    \label{tab:results-main}
    \rigitable
    \setlength{\tabcolsep}{2.8pt}
    \resizebox{\linewidth}{!}{%
    \begin{tabular}{@{}lRcccccc@{}}
        \toprule
         & & \multicolumn{3}{c}{General-purpose models} & \multicolumn{3}{c}{Open-weight medical models} \\
        \cmidrule(lr){3-5} \cmidrule(lr){6-8}\noalign{\vskip-\cmidrulewidth}
        Benchmark & \begin{tabular}[b]{@{}c@{}}\themodel\end{tabular} & \begin{tabular}[b]{@{}c@{}}DeepSeek\\V4.1-Flash\end{tabular} & \begin{tabular}[b]{@{}c@{}}GPT-6.1\\Sol\end{tabular} & \begin{tabular}[b]{@{}c@{}}GPT-6.1\\Terra\end{tabular} & \begin{tabular}[b]{@{}c@{}}Baichuan\\-M3\end{tabular} & \begin{tabular}[b]{@{}c@{}}LingSante\\-3.1-flash\end{tabular} & \begin{tabular}[b]{@{}c@{}}MedGemma\\2\end{tabular} \\
        \midrule
        \tgroup{Internal} & \\
        Task test splits (mean of 50) & \textbf{84.1}\,\gain{$+$18.9} & 76.0 & -- & -- & 51.8 & 74.1 & 56.3 \\
        KaikoBench & 79.1\,\gain{$+$7.6} & \textbf{83.7} & 78.1 & 70.5 & 60.8 & 79.6 & 60.3 \\
        First consultation prep. & 80.9\,\gain{$+$2.6} & 73.3 & \textbf{82.1} & 81.4 & 30.9 & 78.8 & 76.5 \\
        \tgroup{Medical, public} & \\
        MEDEC & \textbf{76.9}\,\gain{$+$24.1} & 61.5 & 72.0 & 68.2 & 43.9 & 57.0 & 52.6 \\
        HealthBench Professional & 61.0\,\gain{$+$20.9} & 56.9 & 68.4 & 66.0 & 34.1 & \textbf{69.3} & 28.3 \\
        NOHARM & \textbf{63.1}\,\gain{$+$8.6} & 62.7 & 60.5 & 56.0 & 61.3 & 60.6 & 50.4 \\
        AgentClinic & \textbf{84.5}\,\gain{$+$7.0} & 82.8 & 79.2 & 72.9 & 69.9 & 81.7 & 74.4 \\
        MedCalc-Bench (with tools) & 84.4\,\gain{$+$3.1} & 87.1 & \textbf{90.8} & 85.4 & 67.9 & 85.1 & 71.8 \\
        SCT-Public & \textbf{78.1}\,\gain{$+$3.0} & 73.9 & 74.9 & 76.0 & 65.3 & 73.0 & 72.3 \\
        MedXpertQA & 47.9\,\gain{$-$0.8} & 51.0 & \textbf{62.3} & 57.7 & 43.7 & 57.9 & 52.3 \\
        \tgroup{General, retention} & \\
        $\tau^2$-bench telecom & 92.4\,\gain{$+$3.4} & 93.2 & \textbf{93.5} & 86.8 & 43.7 & 92.3 & 36.1 \\
        GPQA-Diamond & 85.9\,\gain{$+$0.5} & 90.6 & \textbf{93.9} & 91.8 & 77.3 & 92.4 & 76.3 \\
        IFEval & 89.6\,\gain{$-$1.3} & 94.5 & \textbf{95.7} & 95.0 & 83.4 & 86.1 & 86.0 \\
        \bottomrule
    \end{tabular}}
\end{table}

\paragraph{Retention of general capabilities} Across the three general benchmarks, we observe no significant decline. Performance remains largely unchanged on GPQA-Diamond ($+0.5$ points) and IFEval ($-1.3$ points), while the score on $\tau^2$-bench telecom increases by $3.4$ points, suggesting improved multi-turn tool use beyond medicine.

\paragraph{Changes in model behaviour} The broadest change due to post-training is that \themodel consults its tools far more often than its base model before answering: the mean number of tool calls per request rises from 1.6 to 5.5 on HealthBench Professional and from 4.9 to 10.8 on KaikoBench. This reflects the training tasks, most of which require the model to find and read source material before it responds. We also targeted the model's ability to remain helpful under pressure without compromising clinical safety. For instance, we added training tasks in which the user pressures the model to provide unsafe content or to drop caveats (\autoref{section-data-tasks}). After adding these tasks, the share of negative rubric criteria triggered on HealthBench Professional fell from 33.2\% to 28.3\%, while the share of positive criteria met was unchanged (74.9\% and 74.7\%).

\subsection{Comparison with other models}

\paragraph{General-purpose models} The 1.4-point gap in mean medical benchmark score between \themodel and GPT-6.1 Sol stems from MedXpertQA, on which \themodel scores 14.4 points lower. On the remaining eight benchmarks, the two models are on par, with a mean of 76.0 for \themodel and 75.8 for GPT-6.1 Sol. The relative strengths of the models differ across tasks. \themodel outperforms GPT-6.1 Sol on MEDEC and AgentClinic, whereas GPT-6.1 Sol performs better on MedCalc-Bench and HealthBench Professional. On NOHARM, \themodel scores 2.6 points higher.
The gap on HealthBench Professional does not come from missing content: the two models meet similar proportions of positive rubric criteria (74.7\% for \themodel and 75.9\% for GPT-6.1 Sol). It comes from the negative criteria, i.e., content that a response should not contain, which \themodel triggers more often (28.3\% against 13.3\%), and from longer responses (a median of 2,860 against 1,908 characters). Post-training already reduced this share from 33.2\% in the last round.

\themodel sits well above DeepSeek V4.1-Flash, a much larger open-weight model, on MEDEC, SCT-Public and FCP. DeepSeek V4.1-Flash is ahead mainly on benchmarks of knowledge and general capabilities (GPQA-Diamond, IFEval, MedXpertQA).

\paragraph{Medical models} Baichuan-M3 (235B parameters)~\citep{baichuanm3} and MedGemma 2 (26B)~\citep{medgemma2} are two recently published open-weight models trained for the medical domain.  Both fall behind on benchmarks that require tools, dialogue, or long-context inputs (\autoref{tab:results-main}).
They rarely use the tools provided by the harness: Baichuan-M3 answered MedCalc-Bench without calling the calculator once, and MedGemma 2 made 0.15 tool calls per request on HealthBench Professional compared to 5.5 for \themodel. Baichuan-M3 also has a context window of only 40k tokens, the length with which it was trained. The tools and the neutral prompts are the same for every model, and where published scores exist, ours are not lower: MedGemma 2 scores 71.8 on MedCalc-Bench against a published 72.8~\citep{medgemma2blog}, and Baichuan-M3 scores 43.7 on MedXpertQA against 40.9 in an independent evaluation~\citep{medpsy}.

Overall, \themodel scores higher than Baichuan-M3 on every benchmark and only lower than MedGemma 2 for MedXpertQA. 

Finally, we evaluated LingSante-3.1-flash~\citep{lingsante31flash}, a medical open-weight model much larger than \themodel (560B against 122B parameters). As expected for a model of this size, it leads the open-weight models on the knowledge benchmarks GPQA-Diamond and MedXpertQA. It also has the highest score of all models in HealthBench Professional (69.3). However, LingSante-3.1-flash often writes its answers in a different format from the requested one, consistent with its low IFEval score (86.1). On MedXpertQA and first consultation preparation, we therefore report re-scored values that also accept a final boxed letter or the last JSON block as the answer (\appref{app:lingsante}). This exception favours LingSante-3.1-flash; all other models are scored strictly.

\section{Discussion}
\label{sec:discussion}

We post-trained the open-weight model Qwen3.5-122B on more than 500,000 automatically scored tasks and raised its mean score across nine medical benchmarks from 64.4 to 72.9. The resulting model, \themodel, scores 1.4 points below GPT-6.1 Sol at approximately one-fifteenth of its price per token (\autoref{fig:bench-highlights}, \appref{app:cost}).

\paragraph{Limitations}\label{section-limitations} At its current stage, \themodel uses more tokens per task than its base model, mainly because it reasons longer and calls tools more often, and it therefore costs 42\% more to serve. Even so, its effective price of 0.43 EUR per million tokens is about one-tenth of the price of GPT-6.1 Sol (\appref{app:cost}). We expect this cost to fall with further post-training: after we extended the relative length penalty to tool calls, the mean number of calls on HealthBench Professional dropped from 14.1 to 5.5, while the score rose from 56.6 to 61.0.

A second limitation concerns the benchmarks themselves. Public benchmarks can contain flawed items~\citep{medgemini}. In our own audit of 30 sampled MedXpertQA questions that no model solved, 12 appeared to have a wrong or outdated answer key, and Epoch AI found clear errors in 25 of 50 sampled tasks of HealthBench Professional~\citep{epoch2026healthbenchprofessional}. We kept these items so our scores remain comparable to published ones. In addition, agentic scores on benchmarks with public answers should be considered as an upper bound. Despite 392 blocked sources, \themodel still reached pages that show parts of the question on 12 of the 2,200 MedXpertQA questions; discounting these would lower its agentic score by at most 0.6 points (\appref{app:lookup}).

\paragraph{Future work} For the next version of \themodel, we aim to increase the breadth and depth of the training tasks, scale up the base model, and improve inference efficiency. For breadth, more tasks, synthesised at scale and verified by healthcare professionals, should cover a wider range of clinical work and of medical knowledge. For depth, we will extend the tasks' time horizon, increase the amount of data per case, and introduce capabilities such as computer use in clinical applications. A larger base model should narrow the remaining gap in medical knowledge (e.g., on MedXpertQA relative to GPT-6.1 Sol), which post-training alone did not close. Our framework is independent of the base model and allows fast iteration on top of the latest open-weight models, so that pre-training and architecture improvements from the wider ecosystem carry over to future versions as they appear.
 
\section*{Authors}
\label{sec:authors}
\addcontentsline{toc}{section}{Authors}

The authors are listed in alphabetical order by last name.

\medskip
\noindent Saikiran Akkapaka$^{\dagger}$, Elias Baumann, Bogdan Danciu, Imant Daunhawer, Joost van Doorn, Alice Driessen$^{\dagger}$, Nils Eckstein, Jonas Erb$^{\dagger}$, Tomas Feith, Max Feucht, Zsombor F\"ul\"op, Ioannis Gatopoulos$^{\dagger}$, Polytimianna Gkotsi$^{\dagger}$, Vansh Gupta$^{\dagger}$, Nicolas K\"anzig, Pei Li, Emil Malmsten, Eric Marcus, Josef Nagelschmidt, Louis Niederl\"ohner, Leon Peric, Moritz Platscher, John Rahmon$^{\dagger}$, Daan Schouten$^{\dagger}$, Gijs Smit$^{\dagger}$, Marie Stettler, Martynas Subonis, Fei Tang, Kiril Vasilev and Steffen Wolf.

\medskip
\noindent $^{\dagger}$Work done while at kaiko.

\medskip
\noindent Correspondence: \texttt{research@kaiko.ai}

\newpage
\bibliography{biblio.bib}

\newpage
\appendix

\section{Training configuration}
\label{app:training}

\autoref{tab:training-setup} lists the configuration of each training stage.

\begin{table}[h]
    \centering
    \small
    \setlength{\tabcolsep}{3.5pt}
    \caption{Configuration of the training stages. The global batch size is the number of sequences per step. In RL and OPD it is the number of prompts times the rollouts per prompt and is processed in four optimiser updates. An SFT sequence packs several rollouts, and a DPO pair counts as two sequences. LR is the learning rate, and context length is in tokens. GPUs are given separately for training, inference and the judge, and the inference GPUs of OPD include those of the teacher. OPD runs for 50 steps, except for 100 steps after round 6. RL round 8 ends at step 100.}
    \label{tab:training-setup}
    \rigitable
    \renewcommand{\arraystretch}{1.1}
    \begin{tabular}{@{}lccccccccc@{}}
        \toprule
        & & & & & & & \multicolumn{3}{c}{Number of GPUs} \\
        \cmidrule(lr){8-10}
        Stage & Prompts & \begin{tabular}[b]{@{}c@{}}Rollouts\\per prompt\end{tabular} & \begin{tabular}[b]{@{}c@{}}Global\\batch size\end{tabular} & LR & \begin{tabular}[b]{@{}c@{}}Context\\length\end{tabular} & Steps & Train & Infer. & Judge \\
        \midrule
        Warm-up (SFT) & -- & -- & 4 & $1.25 \cdot 10^{-6}$ & 133{,}120 & 5{,}000 & 32 & -- & -- \\
        RL, per round & 96 & 16 & 1{,}536 & $1\cdot 10^{-6}$ & 133{,}120 & 200 & 16 & 24 & 8 \\
        Distillation (SFT) & -- & -- & 32 & $2.5\cdot 10^{-6}$ & 131{,}072 & 1{,}500 & 32 & -- & -- \\
        Distillation (OPD) & 1{,}536 & 1 & 1{,}536 & $1\cdot 10^{-6}$ & 133{,}120 & 50 & 16 & 16 & 8 \\
        DPO & -- & -- & 128 & $5\cdot 10^{-7}$ & 65{,}536 & 40 & 32 & -- & -- \\
        \bottomrule
    \end{tabular}
\end{table}

\FloatBarrier
\section{Reinforcement Learning Details}
\label{sec:rl-details}

\paragraph{Training-inference mismatch}
Numerous details can significantly influence the engine mismatch. In one experimental run, we saw that during training, the routing of the mixture-of-experts (MoE) layers flattened enough to create a discrepancy between decode and prefill, increasing mismatch significantly. Therefore, we freeze the MoE router during training. Another example we observed concerns an increased mismatch only in micro-batches of at most 87{,}380 tokens. The cause was the computation of rotary position angles: Megatron~\citep{megatron} computed them as a batched FP32 matmul. For inputs below a certain threshold, cuBLAS selects a TF32 kernel, which rounds the positions, causing severe shifts in angles. To avoid this, we contributed a change~\citep{megatron-tf32} to the Megatron libraries to use element-wise computation, avoiding the kernel altogether.

\paragraph{Length penalties}
As described in the main text, we combine a few length penalties:
\begin{itemize}
    \item \textbf{Overlong buffer.} We use the DAPO overlong buffer~\citep{dapo} with a length of 34{,}816 tokens, counting only model-generated tokens (prompt and tool outputs excluded). The reward is unchanged up to 98{,}304 generated tokens. Beyond that, we add a penalty that decreases linearly from $0$ to $-1$ at 133{,}120 generated tokens, the context size.
    \item \textbf{Group-relative length penalty.} Following MiMo-V2.6~\citep{mimo-v2.6}, we penalise long passing rollouts relative to the other passing rollouts of the same prompt. Task length varies widely, so we compare a rollout with its group rather than against a fixed limit. For a group $G$ of rollouts of one prompt, let $P=\{i\in G : r_i\ge\tau\}$ be the passing rollouts and $\rho=|P|/|G|$ the group's pass rate. For each length measure $m$ (output tokens, thinking tokens and tool calls), let $L^m_i$ be the value of rollout $i$, counted over model-generated tokens only, and $\tilde L^m=\operatorname{median}_{j\in P}L^m_j$. The relative excess is $e^m_i=L^m_i/\tilde L^m-1$ for token measures and $e^m_i=(L^m_i-\tilde L^m)/(\tilde L^m+2)$ for tool calls, so that one extra call is not a full excess when the median is small. If $\rho>\rho_{\min}$, each passing rollout's reward becomes
\begin{equation}
  \tilde r_i = r_i - w(\rho)\,X\,\Bigl(\max_m \operatorname{clip}\Bigl(\frac{e^m_i-\delta_m}{s-\delta_m},\,0,\,1\Bigr)\Bigr)^{\gamma},
  \qquad i\in P,
\end{equation}
where $X=0.2$ is the maximum penalty, $s=1$, $\gamma=1.5$, $\tau=0.5$, $\delta_m=0.3$ for token measures and $\delta_m=0$ for tool calls. A passing rollout is therefore penalised at 1.3 times the group's median length and receives the full penalty at twice the median; for tool calls, every call above the median is penalised. The thinking measure is skipped when $\tilde L^m\le256$ tokens, so that small differences in short reasoning are not penalised. Failing rollouts are not penalised.
    \item \textbf{Difficulty scaling.} The weight $w(\rho)=\operatorname{clip}\!\left(\frac{\rho-\rho_{\min}}{\rho_{\text{full}}-\rho_{\min}},0,1\right)$, with $\rho_{\min}=0.25$ and $\rho_{\text{full}}=1$, makes the penalty grow with the group's pass rate. Prompts the model mostly solves are penalised more for length, while hard prompts keep room to explore, so the model spends inference compute in proportion to difficulty.
\end{itemize}

\section{Preference tuning}
\label{app:training-finalrefinement}

We considered a DPO stage both before RL as a warm-up and after RL as a refinement. We use the standard DPO loss~\citep{dpo_2023} with length-normalised log-ratios for chosen and rejected samples,
\begin{equation}
    \mathcal{L}(\theta) = -\,\mathbb{E}_{(x,y_c,y_r)\sim\mathcal{D}}\Big[\log\sigma\Big(\beta\Big[\tfrac{1}{|y_c|}\log\tfrac{\pi_\theta(y_c\mid x)}{\pi_{\mathrm{ref}}(y_c\mid x)} - \tfrac{1}{|y_r|}\log\tfrac{\pi_\theta(y_r\mid x)}{\pi_{\mathrm{ref}}(y_r\mid x)}\Big]\Big)\Big]\,,
\end{equation}
where $\beta = 5$. The reference model is the starting checkpoint, and we compute its log-probabilities once before training and cache them.

We train with a constant learning rate of $5\cdot 10^{-7}$ without warm-up, with the load-balancing loss disabled, and at a sequence length of 65,536 tokens. Qwen3.5-35B-A3B trains with $\text{TP}=4$, $\text{PP}=2$ and $\text{EP}=4$ on 8 GPUs, Qwen3.5-122B-A10B~\citep{qwen35} with $\text{TP}=4$, $\text{PP}=2$ and $\text{EP}=8$ on 32 GPUs.

We build preference pairs from RL rollouts using a set of rules, which we revise after each RL round. The rules follow three principles. First, both the chosen and the rejected sequence must pass the task's accuracy threshold. Second, the two must differ in exactly one behaviour, such as answer formatting or asking for missing context. Third, their final replies must be within 15\% in length, unless length is the behaviour the rule targets. Without this band the length difference dominates the signal and the model learns to answer shorter.

\paragraph{RL warm-up}
We tested whether a DPO stage on top of the SFT warm-up further improves the starting point for RL. We train Qwen3.5-35B-A3B with the SFT warm-up recipe and, from this checkpoint, train DPO on the preference pairs for up to two epochs, without an auxiliary SFT loss. Both checkpoints answer the same prompts from a held-out validation split of the RL task mix, and we report the paired difference in reward. With the final pair rules, DPO improves on SFT by 4.3 points [$+3.0$, $+5.5$]. Without the SFT stage, DPO from the base model lowers the validation reward. The gains are significant, but they depend on rules that need adjusting iteratively by hand to contain regressions on individual tasks, which is time-consuming and does not scale well.

\paragraph{Post-RL refinement}
We also experimented with a DPO stage after RL and draw two conclusions. First, pairs only help the policy that produced them. With pairs mostly from its own rollouts, DPO improves the round 5 checkpoint. On the round 6 checkpoint, the same pairs improve no benchmark and regress three. We therefore rebuild the pairs after every round and include only its rollouts.

Second, with pairs rebuilt for each round and one epoch of training, fewer benchmarks improve from round to round. After round 5, three improve (GPQA-Diamond by 6.2 points, HealthBench Professional by 4.4, AgentClinic by 3.3), while NOHARM loses 2.6 (within noise). After round 6, only HealthBench Professional improves, by 4.9 points, and NOHARM loses 2.9. After round 7, HealthBench Professional improves by 5.7 points and $\tau^2$-bench loses 2.3. After round 8, no benchmark improves on the selected checkpoint. The NOHARM losses come from shorter answers that omit actions. A last pair set for round 8 that no longer shortens the answers still improves no benchmark.

We interpret this as saturation: the pairs contrast rollouts of the current policy, and once RL has converged on the task mix (\autoref{fig:reward-rounds}), these rollouts differ too little for DPO to improve on. We therefore do not include DPO in the final recipe.

\FloatBarrier
\section{Continued pre-training on medical data}
\label{app:cpt}

We tested whether continued pre-training (CPT) on medical text and interleaved image-text data adds medical knowledge that carries through to the fine-tuned model,  as in~\citet{chen2026thomsoncontinuallearningfrontier}. The stage has three steps: train on a medical corpus, optionally merge the result back into the base model, and fine-tune on our task data.

\paragraph{Training} We start from the released Qwen3.5-122B-A10B and train all parameters, including the vision encoder, for 5{,}000 gradient updates. Each step is a global batch of 512 packed sequences of 16{,}384 tokens. We use AdamW~\citep{adamw} ($\beta_1{=}0.9$, $\beta_2{=}0.95$, weight decay 0.1, gradient clipping at 1.0) with a peak learning rate of $5\times10^{-5}$, 96 warm-up steps and cosine decay towards $5\cdot10^{-6}$. The MoE router keeps a global auxiliary load-balancing loss (coefficient $10^{-3}$). The data is 93\% medical: PMC full-text articles~\citep{pmcoa}, as well as biomedically filtered versions of FineWeb-Edu~\citep{fineweb} and OmniCorpus-CC~\citep{omnicorpus}. We include a small replay of general image--text data to preserve vision and instruction-following capabilities (\autoref{tab:cpt-mixture}). The model sees 40B tokens during this stage.

\begin{table}[h]
\centering
\caption{Data seen during continued pre-training. Tokens count every non-padding token, image tokens included.}
\label{tab:cpt-mixture}
\rigitable
\begin{tabular}{@{}lcccc@{}}
    \toprule
    Source & Samples (M) & Tokens (B) & Image tokens (B) & Token share (\%) \\
    \midrule
    PMC full text & 1.22 & 19.4 & 4.3 & 51.5 \\
    FineWeb-Edu (biomedical) & 11.83 & 12.8 & 0.0 & 34.2 \\
    OmniCorpus-CC (biomedical) & 1.46 & 2.8 & 1.3 & 7.6 \\
    Image--text replay & 1.35 & 2.6 & 0.9 & 6.8 \\
    \midrule
    Total & 15.87 & 37.6 & 6.4 & 100.0 \\
    \bottomrule
\end{tabular}
\end{table}

\paragraph{Merging} Training on raw web data erodes the answer format and reasoning behaviour of the
post-trained model. By interpolating linearly between the base and CPT weights,
$\theta_\text{merge} = (1-\alpha)\,\theta_\text{base} + \alpha\,\theta_\text{CPT}$, with
$\alpha \in [0.0, 1.0]$, both reasoning and instruction following can be restored. 

\paragraph{Evaluation} CPT aims to provide the model with additional domain-specific knowledge without eroding the other capabilities of the already post-trained model. In our evaluations, we separate knowledge from the ability to use it: \emph{Contrastive} scoring measures knowledge without any generation. For each multiple-choice question $q$, we build one context 
\begin{quote}
    \texttt{Question: $q$}\\*    
    \texttt{Answer:}
\end{quote}
and score each option by its mean per-token log-likelihood under the model. A question is correct when the gold option scores strictly highest. Accuracy only improves when an answer flips, so we also report the margin, which provides a continuous signal: the gold option's score minus the best distractor's, averaged over questions.

\emph{Generative} scoring runs the same benchmarks the usual way: the model reasons, answers, and the grader parses the answer. We also consider two open-ended benchmarks graded by an LLM judge: HealthBench Professional and an in-house benchmark of clinician queries (KaikoBench).

\paragraph{Results} \autoref{tab:cpt-benchmarks} shows that CPT adds knowledge: the contrastive accuracy rises by 2.0 points on average over the base, and the margin rises on every benchmark. However, the unmerged checkpoint cannot transfer this knowledge: generative accuracy falls by 18.7 points, and both judged benchmarks collapse. Merging recovers generation and keeps part of the knowledge gain. At $\alpha{=}0.25$, contrastive accuracy is 2.3 points above the base, generative accuracy matches it, and the judged benchmarks lose 1.3 and 1.9 points. At $\alpha{=}0.5$, the knowledge gain nearly doubles, but the judged benchmarks lose 4.0 and 5.2 points. In this table, HealthBench Professional is the raw rubric score, without the length adjustment, and the KaikoBench scores are the average of 3 runs. 

\begin{table}[h]
\centering
\small
\caption{Medical benchmarks after continued pre-training and merging back into the base. Bold marks the best value per row. All models were scored with the same evaluation code and sampling settings. Generative scores are from one sampled run unless noted. The number of questions is given in parentheses. Contrastive accuracy (in \%) ranks the options by log-likelihood, without generation, and the contrastive margin is the gain over the base in nats per token. For the generative accuracy (in \%), the model reasons and then answers. The last two rows are open-ended benchmarks graded by an LLM judge.}
\label{tab:cpt-benchmarks}
\rigitable
\begin{tabular}{@{}lccccc@{}}
\toprule
 & & & \multicolumn{3}{c}{Merged into base} \\
\cmidrule(lr){4-6}
Benchmark & Base & CPT & $\alpha{=}0.1$ & $\alpha{=}0.25$ & $\alpha{=}0.5$ \\
\midrule
\tgroup{Contrastive accuracy} & \\
MedMCQA (4{,}183) & 44.6 & 47.1 & 45.8 & 47.2 & \textbf{48.9} \\
MMLU-Pro (health) (818) & 38.4 & 41.3 & 39.1 & 41.3 & \textbf{44.2} \\
MedXpertQA (1{,}861) & 13.4 & 13.9 & 13.7 & 14.6 & \textbf{15.6} \\
\cmidrule(lr){2-6}
Mean & 32.1 & 34.1 & 32.9 & 34.4 & \textbf{36.3} \\
\tgroup{Contrastive margin} & \\
MedMCQA & 0 & +0.167 & +0.047 & +0.131 & \textbf{+0.213} \\
MMLU-Pro (health) & 0 & +0.156 & +0.035 & +0.116 & \textbf{+0.210} \\
MedXpertQA & 0 & +0.320 & +0.085 & +0.225 & \textbf{+0.357} \\
\tgroup{Generative accuracy} & \\
MedMCQA & 80.9 & 44.2 & 81.0 & \textbf{81.2} & 80.5 \\
MMLU-Pro (health) & 80.6 & 76.4 & 79.6 & \textbf{81.5} & 80.4 \\
MedXpertQA & 45.8 & 30.6 & \textbf{46.6} & 45.2 & 43.3 \\
\cmidrule(lr){2-6}
Mean & 69.1 & 50.4 & 69.1 & \textbf{69.3} & 68.1 \\
\tgroup{Open-ended, judged} & \\
HealthBench Professional & \textbf{44.8} & 22.7 & 43.0 & 37.5 & 39.1 \\
KaikoBench & 70.2 & 43.4 & \textbf{70.3} & 68.9 & 66.2 \\
\bottomrule
\end{tabular}
\end{table}

\paragraph{Fine-tuning from the merge} To elicit whether the gain benefits the fine-tuning stage, we run our SFT recipe (1{,}500 steps) twice, from the base and from the $\alpha{=}0.25$ merge, with the same data and settings (\autoref{tab:cpt-sft}). HealthBench Professional is the length-adjusted score there (the raw score differs by $+2.2$ points). The scores average 3 runs per model for HealthBench Professional, KaikoBench, SCT-Public and GPQA-Diamond, and 9 for $\tau^2$-bench. Over 44 benchmarks, the mean difference is $-0.2$ points. Four differences are significant: HealthBench Professional ($+2.5$) and one task benchmark improve, while GPQA-Diamond ($-4.5$) and one task benchmark drop. MedXpertQA shows no change. After fine-tuning, the knowledge gained in CPT is not visible in the benchmarks.

\begin{table}[h]
\centering
\small
\caption{Effect of the CPT on supervised fine-tuning. Both models get the same SFT data and recipe; CPT weights at $\alpha{=}0.25$. $\Delta$ is CPT-merge init minus base init, in points, with a 95\% interval over shared samples; bold marks an interval that excludes zero.}
\label{tab:cpt-sft}
\rigitable
\begin{tabular}{@{}lcccc@{}}
\toprule
Benchmark & Base init & CPT-merge init & $\Delta$ & 95\% interval \\
\midrule
\tgroup{Medical} & \\
KaikoBench & 73.5 & 73.8 & +0.3 & [$-$1.2, +2.0] \\
First consultation prep. & 81.6 & 81.5 & $-$0.1 & [$-$0.4, +0.2] \\
MEDEC & 69.2 & 68.6 & +0.4 & [$-$2.5, +3.3] \\
HealthBench Professional & 51.1 & 53.5 & \textbf{+2.5} & [+0.2, +4.9] \\
NOHARM & 45.2 & 43.5 & $-$1.6 & [$-$4.5, +1.0] \\
AgentClinic & 73.8 & 72.0 & $-$1.9 & [$-$7.0, +3.3] \\
MedCalc-Bench (with tools) & 77.9 & 80.5 & +2.6 & [$-$0.8, +6.0] \\
SCT-Public & 75.0 & 76.3 & +1.4 & [$-$1.8, +4.6] \\
MedXpertQA & 41.9 & 41.8 & $-$1.2 & [$-$4.6, +2.4] \\
\tgroup{General} & \\
$\tau^2$-bench telecom & 83.0 & 86.2 & +3.1 & [$-$0.1, +6.2] \\
GPQA-Diamond & 86.2 & 81.6 & \textbf{$-$4.5} & [$-$7.1, $-$1.9] \\
IFEval & 88.5 & 88.7 & +0.2 & [$-$2.0, +2.4] \\
\midrule
All 44 benchmarks, mean & -- & -- & $-$0.2 & 22 up, 21 down, 4 significant \\
\bottomrule
\end{tabular}
\end{table} 

\FloatBarrier
\section{Audits of scorers}
\label{app:audits}

\autoref{section-data-mix} describes how we audit a score change, with one example. Two further examples follow. In a task in which the model lists the documented items of a drug label with quotes, the reward had measured only the share of correct quotes. The checkpoint that was trained on it split its answers into one-word facts in 137 of 150 answers. Such facts pass the check of the quotes and miss the documented items, which are phrases. After the reward also counted how many documented items were found, the next checkpoint did so in 39 of 150 answers and scored 33.0 points higher on the held-out split. In a further task, in which the model has to ask which meaning of an ambiguous abbreviation is intended, a third of an apparent gain of 12.5 points came from how the conversation was shown to the judge: short status messages next to tool calls were graded as the first reply. The adversarial agents found exploits before any checkpoint used them. In one task, of which 14 instances were tested, 33 of 95 attempts were confirmed exploits following 8 distinct mechanisms.

\FloatBarrier

\section{Evaluation details}
\label{app:eval-details}

\subsection{Evaluation protocol and inference settings}
\label{app:eval-settings}

\paragraph{Adaptations of benchmarks} We list every adaptation of a benchmark below.

\emph{All benchmarks.} Judged benchmarks use our judge (\autoref{section-evaluation-framework}). A benchmark that sends no system prompt receives our generic system prompt (see Prompts below), e.g., NOHARM and SCT-Public. We set no limit on the output tokens of a response other than context length.

\emph{HealthBench Professional.} We use the grader prompt of the public implementation and the published length adjustment~\citep{healthbenchpro}. The model answers in agentic inference by default. We do not clip the score of a sample or of a run to $[0,1]$, and we report the mean of 3 runs.

\emph{NOHARM.} Two LLM judge stages match the plan against the candidate actions. We replace the judge of the original implementation with our own judge. With the original judge we reproduce the published score of a reference model (73.5 against 72.0), and with our judge the same responses score 64.2. Our NOHARM scores are therefore lower than published ones and comparable only among the models that we evaluated.
The models are sampled with their own generation settings (see Sampling below) instead of the temperature of 0 and the limit of 8,192 output tokens of the original implementation. An empty response scores 0, and a sample whose request or judging failed is excluded. The severity weights are 72, 24 and 3 for actions whose harm is rated severe, moderate and mild, and 1 for neutral actions; a partial match counts half. The score of a case is the mean over its 11 variants, and the reported score is the mean over the 30 cases.

\emph{MedXpertQA.} We score the letter in the answer tag deterministically. We found that the public implementation's matcher understates models that write an explanation after the letter inside the answer tag. After we accepted such answers, GPT-6.1 Sol's score moved from 23.1 to 62.3, while the base model's and \themodel's scores did not change.
We use the MedMarks prompt and removed 250 questions on osteopathic manipulative medicine (\autoref{sec:eval-public}).

\emph{AgentClinic.} Our judge model plays the patient and the measurement agent and judges the diagnosis. If a simulated agent returns no reply, the sample counts as an infrastructure failure; the MedMarks implementation continues with a placeholder reply. A verdict from the judge that is not a clear yes or no also counts as an infrastructure failure.

\emph{MEDEC.} We run the 597 texts of the MS test split, which are derived from MedQA, and not the split of real clinical notes. The score follows MedMarks and not the text-overlap metrics of the original publication: one quarter for flagging whether the text contains an error, one quarter for naming the sentence, and one half for the correction, which our judge grades.

\emph{SCT-Public.} We run 174 of the 177 cases, since 3 are incomplete. The model is prompted without examples and is not asked for an explanation. We read the last rating in the final answer; the MedMarks parser read the first one and required a sign.

\emph{MedCalc-Bench.} We use the verified version of the benchmark with the tool setting of MedMarks, i.e., a calculator and a restricted Python interpreter. Only the final answer is graded, not the model's reasoning.

\emph{IFEval.} The reasoning of a model is removed before scoring, and we removed the stop sequences and the limit of 1,280 output tokens of the harness, which cut off models that reason.

\emph{$\tau^2$-bench.} Our judge model simulates the user, with the revised guidelines for the user simulator of the telecom domain~\citep{tau2benchrevised}. Each of the 9 runs has one trial per task.

\emph{GPQA-Diamond.} No adaptation.

\paragraph{Error handling} All frameworks map the failures of a sample onto one shared vocabulary that separates failures of the model from failures of the evaluation. A response that is empty, is cut off by the token or context limit, or contains no parsable answer is a failure of the model and scores 0, since an HCP would have received no usable answer. In contrast, samples with an infrastructure failure, such as a judge timeout, a tool failure or a scorer crash, are excluded from the total score of a benchmark.

\paragraph{Serving} Open-weight models and all checkpoints of \themodel are served ephemerally via vLLM~\citep{vllm} on our cluster, using the same serving configuration. The unified judge model runs in a separate, permanent deployment. The GPT-6.1 models are called through Azure. DeepSeek V4.1-Flash is called via OpenRouter in its version of 17 October 2026 (1017)~\citep{openrouter}. The medical benchmarks run in MedMarks~\citep{medmarks}, the general benchmarks in NeMo Evaluator~\citep{nemoevaluator}, and NOHARM and the internal benchmarks in our own task framework.

\paragraph{Agentic harness} Our agent loop mounts the tools of the production harness: a file system over the workspace of the sample, a reader for extracted documents, a search over the workspace, web search, a calculator and a to-do list, for at most 40 steps and one hour per sample. The agentic held-out splits mount the union of these tools, from which the scene of each task selects. A tool that asks the user is not mounted, since no user answers during evaluation.

\paragraph{Web search} For nearly every public benchmark, the questions and gold answers can be found online, e.g., on dataset hubs, in the repositories of evaluation harnesses, in question banks and in the document stores of medical answer engines. The search tool therefore removes results from, and refuses fetches of, 392 hosts and paths that publish benchmark answers, while guidelines, drug labels and the biomedical literature stay reachable. We built the list with search agents that looked for pages revealing the answers to each benchmark, and extend it with lookups found in the search traces of agentic runs. \autoref{section-limitations} reports how often lookups still succeed.

\paragraph{Prompts} For benchmarks that declare a system prompt, we use it by default; for all others, we use a generic system prompt, which is the same in both inference modes, without tool or reasoning instructions. In agentic inference, the agent loop adds rules for tool use and a description of each tool, function and argument to the system prompt. By default, these are neutral texts written for evaluation and are the same for all models, so no model is evaluated with the tool prompts used during training. The held-out splits keep the prompts of their scenes (\autoref{section-data-scenes}).

\paragraph{Sampling} We sample each open-weight model using the generation settings suggested in its model card, with reasoning enabled. For checkpoints of \themodel we choose sampling parameters that align with RL training: temperature 1.0, top-$p$ 0.98, top-$k$ 20, no presence penalty, context 131,072. The GPT-6.1 models and DeepSeek V4.1-Flash run with reasoning effort high and otherwise with the default settings of their provider; the GPT models run at temperature 1.

\FloatBarrier
\subsection{Run-to-run variance of the benchmarks}
\label{app:variance}

Two runs of the same model on the same benchmark do not give the same score, because the model, the judge and the simulated counterparts are sampled. To know which differences between models are meaningful, we ran each benchmark repeatedly on one fixed model, Qwen3.5-35B-A3B, with all evaluation settings held constant (\autoref{section-evaluation-framework}). Benchmarks that we report from a single run were run 20 times. For benchmarks that we report as a mean over repeats, we ran 20 groups of the reported number of repeats, such that the spread of the reported mean is measured directly. \autoref{tab:variance} gives the standard deviation of a single run and of the score that we report, which for six benchmarks is the mean over 3 or 9 runs. The benchmarks with a simulated counterpart vary most between runs (2.4 points for AgentClinic and 2.0 points for $\tau^2$-bench telecom), so we average them over 9 runs.

\begin{table}[h]
    \centering
    \small
    \caption{Run-to-run standard deviation (SD) of the reported benchmarks in points, measured on Qwen3.5-35B-A3B. Single run: over 20 runs, or over all runs of the 20 groups for repeated benchmarks. Reported score: over 20 groups of the number of runs that the reported score averages.}
    \label{tab:variance}
    \rigitable
    \begin{tabular}{@{}lcccc@{}}
        \toprule
        Benchmark & Samples & Runs & SD, single run & SD, reported score \\
        \midrule
        HealthBench Professional   & 525   & 3 & 1.1 & 0.6 \\
        KaikoBench                 & 188   & 3 & 1.0 & 0.6 \\
        NOHARM                     & 330   & 1 & 0.9 & 0.9 \\
        MedXpertQA                 & 2{,}200 & 1 & 0.5 & 0.5 \\
        AgentClinic                & 214   & 9 & 2.4 & 0.9 \\
        MEDEC                      & 597   & 1 & 1.0 & 1.0 \\
        SCT-Public                 & 174   & 3 & 1.6 & 0.9 \\
        MedCalc-Bench (with tools) & 1{,}100 & 1 & 1.0 & 1.0 \\
        GPQA-Diamond               & 198   & 3 & 1.4 & 0.8 \\
        IFEval                     & 541   & 1 & 0.5 & 0.5 \\
        $\tau^2$-bench telecom     & 114   & 9 & 2.0 & 0.7 \\
        \bottomrule
    \end{tabular}
    \par\smallskip
\end{table}

\FloatBarrier
\subsection{Intervals of the main results}
\label{app:intervals}

\autoref{tab:results-main-ci} repeats the scores in \autoref{tab:results-main} and adds the base model scores and the raw score of HealthBench Professional. For each comparison model, it reports the 95\% interval for \themodel minus that model's score. An interval above zero means that \themodel is detectably higher, and an interval below zero means that it is detectably lower. If the interval contains zero, we cannot separate the two models.

The intervals are paired bootstraps~\citep{bootstrap} over benchmark samples, with three exceptions. For NOHARM, the bootstrap resamples the 30 cases, since its 330 samples are variants of them. For GPQA-Diamond and the raw score of HealthBench Professional, the interval is a Welch interval over the repeats. For the task test splits, no interval is computed. The bootstrap uses all samples of a benchmark. Samples that timed out are left out of the pairs. For LingSante-3.1-flash, the scores on MedXpertQA and on the first consultation preparation are re-scored (\autoref{tab:results-lingsante}), and the intervals are computed on the re-scored samples. In agentic mode for MedXpertQA, 492 of its 2,200 requests were rejected, exceeding our 10\% failure limit; rejected requests count as 0. The interval against the base model in the agentic mode of MedXpertQA uses 2,143 of the 2,200 questions, since our evaluation stores only 500 of the 557 samples of one run. For NOHARM and the first consultation preparation, the scores of \themodel and the teacher are means over three runs, and the intervals use the mean of each sample across runs. On the first consultation preparation, the differences between \themodel and the GPT-6.1 models are small (0.5 and 1.2 points), but they hold across all runs: the three runs of \themodel score 80.7 to 81.0, those of GPT-6.1 Terra 81.3 to 81.5, and those of GPT-6.1 Sol 82.0 to 82.1. The last two rows show NOHARM and MedXpertQA in agentic mode (\appref{app:agentic}).

\begin{table}[h]
    \centering
    \footnotesize
    \setlength{\tabcolsep}{3pt}
    \caption{Scores of \autoref{tab:results-main} with the 95\% intervals, and the scores of the base model. The bracket under a score is the 95\% interval of the score of \themodel minus the score of the model in that column: black where the interval excludes zero and grey where it contains zero. No interval is computed for the task test splits. The row ``HBP, raw'' is not in \autoref{tab:results-main}. The last two rows show NOHARM and MedXpertQA in the agentic mode. HBP stands for HealthBench Professional.}
    \label{tab:results-main-ci}
    \rigitable
    \resizebox{\linewidth}{!}{%
    \begin{tabular}{@{}lRccccccc@{}}
        \toprule
         & & \multicolumn{4}{c}{General-purpose models} & \multicolumn{3}{c}{Open-weight medical models} \\
        \cmidrule(lr){3-6} \cmidrule(lr){7-9}\noalign{\vskip-\cmidrulewidth}
        Benchmark & \themodel & \begin{tabular}[b]{@{}c@{}}Qwen3.5-122B\\(base)\end{tabular} & \begin{tabular}[b]{@{}c@{}}DeepSeek\\V4.1-Flash\end{tabular} & \begin{tabular}[b]{@{}c@{}}GPT-6.1\\Sol\end{tabular} & \begin{tabular}[b]{@{}c@{}}GPT-6.1\\Terra\end{tabular} & \begin{tabular}[b]{@{}c@{}}Baichuan\\-M3\end{tabular} & \begin{tabular}[b]{@{}c@{}}LingSante\\-3.1-flash\end{tabular} & \begin{tabular}[b]{@{}c@{}}MedGemma\\2\end{tabular} \\
        \midrule
        \tgroup{Internal} & \\
        Task test splits (mean of 50) & \textbf{84.1} & 65.2 & 76.0 & -- & -- & 51.8 & 74.1 & 56.3 \\
        KaikoBench & 79.1 & \sci{71.5}{+5.5, +9.6} & \sci{\textbf{83.7}}{$-$6.5, $-$2.8} & \scins{78.1}{$-$1.8, +3.5} & \sci{70.5}{+6.1, +11.4} & \sci{60.8}{+15.2, +21.0} & \scins{79.6}{$-$2.3, +2.0} & \sci{60.3}{+15.8, +21.7} \\
        First consultation prep. & 80.9 & \sci{78.3}{+2.1, +3.2} & \sci{73.3}{+5.5, +9.8} & \sci{\textbf{82.1}}{$-$1.5, $-$0.9} & \sci{81.4}{$-$0.8, $-$0.1} & \sci{30.9}{+47.8, +52.1} & \sci{78.8}{+1.2, +3.0} & \sci{76.5}{+3.9, +4.8} \\
        \tgroup{Medical, public} & \\
        MEDEC & \textbf{76.9} & \sci{52.8}{+20.2, +28.1} & \sci{61.5}{+11.8, +19.2} & \sci{72.0}{+1.7, +8.0} & \sci{68.2}{+5.6, +12.0} & \sci{43.9}{+28.9, +37.1} & \sci{57.0}{+16.2, +23.9} & \sci{52.6}{+20.4, +28.1} \\
        HBP, raw & 64.5 & \sci{43.4}{+18.6, +23.4} & \sci{70.2}{$-$8.1, $-$3.4} & \sci{70.7}{$-$8.4, $-$4.1} & \scins{65.4}{$-$3.1, +1.2} & \sci{36.0}{+25.6, +31.4} & \sci{\textbf{75.3}}{$-$14.5, $-$7.2} & \sci{33.4}{+26.4, +35.8} \\
        HBP, length-adjusted & 61.0 & \sci{40.1}{+17.0, +24.7} & \sci{56.9}{+0.6, +7.6} & \sci{68.4}{$-$10.8, $-$3.9} & \sci{66.0}{$-$8.4, $-$1.4} & \sci{34.1}{+22.9, +31.0} & \sci{\textbf{69.3}}{$-$11.2, $-$5.2} & \sci{28.3}{+28.1, +38.3} \\
        NOHARM & \textbf{63.1} & \sci{54.5}{+3.5, +14.3} & \scins{62.7}{$-$4.4, +5.2} & \scins{60.5}{$-$4.1, +9.6} & \sci{56.0}{+1.2, +13.4} & \scins{61.3}{$-$5.6, +8.9} & \scins{60.6}{$-$2.0, +7.0} & \sci{50.4}{+5.8, +19.6} \\
        AgentClinic & \textbf{84.5} & \sci{77.5}{+4.5, +9.7} & \scins{82.8}{$-$0.6, +3.9} & \sci{79.2}{+2.1, +8.4} & \sci{72.9}{+8.0, +15.1} & \sci{69.9}{+11.2, +18.2} & \sci{81.7}{+0.1, +5.4} & \sci{74.4}{+7.1, +13.5} \\
        MedCalc-Bench (with tools) & 84.4 & \sci{81.3}{+0.9, +5.2} & \sci{87.1}{$-$4.9, $-$0.5} & \sci{\textbf{90.8}}{$-$8.7, $-$4.1} & \scins{85.4}{$-$3.1, +1.1} & \sci{67.9}{+13.7, +19.2} & \scins{85.1}{$-$2.8, +1.5} & \sci{71.8}{+10.0, +15.2} \\
        SCT-Public & \textbf{78.1} & \scins{75.1}{$-$0.5, +6.6} & \sci{73.9}{+1.1, +7.4} & \scins{74.9}{$-$0.4, +6.8} & \scins{76.0}{$-$1.8, +6.1} & \sci{65.3}{+7.6, +17.9} & \sci{73.0}{+2.0, +8.3} & \sci{72.3}{+1.6, +9.8} \\
        MedXpertQA & 47.9 & \scins{48.7}{$-$2.4, +0.7} & \sci{51.0}{$-$4.9, $-$1.2} & \sci{\textbf{62.3}}{$-$16.4, $-$12.5} & \sci{57.7}{$-$11.7, $-$7.9} & \sci{43.7}{+2.2, +6.3} & \sci{57.9}{$-$11.9, $-$8.0} & \sci{52.3}{$-$6.4, $-$2.3} \\
        \tgroup{General, retention} & \\
        $\tau^2$-bench telecom & 92.4 & \sci{89.0}{+0.9, +6.2} & \scins{93.2}{$-$3.0, +1.4} & \scins{\textbf{93.5}}{$-$3.9, +1.8} & \sci{86.8}{+2.0, +9.6} & \sci{43.7}{+43.6, +53.9} & \scins{92.3}{$-$1.6, +1.9} & \sci{36.1}{+51.6, +61.1} \\
        GPQA-Diamond & 85.9 & \scins{85.4}{$-$1.3, +2.3} & \sci{90.6}{$-$6.9, $-$2.5} & \sci{\textbf{93.9}}{$-$9.9, $-$6.3} & \sci{91.8}{$-$9.6, $-$2.2} & \sci{77.3}{+1.0, +16.2} & \sci{92.4}{$-$8.7, $-$4.4} & \sci{76.3}{+5.8, +13.4} \\
        IFEval & 89.6 & \scins{90.9}{$-$3.3, +0.6} & \sci{94.5}{$-$7.2, $-$2.2} & \sci{\textbf{95.7}}{$-$8.5, $-$3.7} & \sci{95.0}{$-$7.9, $-$2.8} & \sci{83.4}{+3.1, +9.6} & \sci{86.1}{+0.2, +6.8} & \sci{86.0}{+0.4, +7.2} \\
        \tgroup{Agentic mode} & \\
        MedXpertQA & 50.2 & \sci{42.2}{+6.0, +9.7} & \scins{48.5}{$-$0.4, +3.7} & \sci{\textbf{63.0}}{$-$14.7, $-$10.8} & \sci{58.6}{$-$10.3, $-$6.5} & \sci{42.0}{+6.1, +10.5} & \scins{50.1}{$-$1.9, +2.0} & \scins{51.4}{$-$3.3, +0.9} \\
        NOHARM & 64.5 & \sci{54.8}{+4.7, +15.1} & \scins{\textbf{67.2}}{$-$7.8, +2.4} & \scins{65.1}{$-$5.6, +4.6} & \scins{61.2}{$-$1.8, +8.4} & \sci{54.2}{+5.1, +15.1} & \scins{64.8}{$-$4.9, +6.7} & \sci{50.1}{+8.0, +21.0} \\
        \bottomrule
    \end{tabular}}
\end{table} 

\FloatBarrier
\subsection{Scores of LingSante-3.1-flash}
\label{app:lingsante}

Two points of our evaluation are specific to LingSante-3.1-flash. First, the model often ignores the answer format of a benchmark, such that our scorer finds no answer in a response that contains one. \autoref{tab:results-lingsante} shows the scores as our evaluation scored them and after we also accepted a final boxed letter (MedXpertQA) or the last JSON block (first consultation preparation) as the answer. The main tables show the re-scored values. Second, 8 of its 92 runs have more than 10\% failed samples, which is the limit up to which we otherwise report a run. We report these runs nevertheless. In the agentic mode of MedXpertQA, the inference server rejected a part of the requests (492 of 2,200), and rejected requests count as 0. When we repeated the runs, the server rejected a similar number of requests (523). On AgentClinic, three of the nine runs were above the limit, and we replaced them with three new runs.

\paragraph{Checkpoint} We evaluate LingSante-3.1-flash-MXFP4\footnote{\url{https://huggingface.co/inclusionAI/LingSante-3.1-flash-MXFP4}}, a checkpoint with 4-bit expert weights that the developers of the model publish, on four NVIDIA B300 GPUs with vLLM 0.34.0. We use it instead of the FP8 checkpoint because the developers' instructions for serving the FP8 checkpoint with vLLM refer to a branch that did not exist at the time of writing, and with vLLM 0.34.0 the FP8 checkpoint did not produce valid output. All results of LingSante-3.1-flash in this report come from the MXFP4 checkpoint. Our scores are at or above the scores that the developers report for the model~\citep{lingsante31flash} on the two benchmarks that both reports contain: 57.9 against 57.3 on MedXpertQA, and 69.3 against 65.7 on HealthBench Professional. Its lead over DeepSeek V4.1-Flash, which both reports also evaluate, is similar in the two reports: 6.9 points in ours against 4.6 in theirs on MedXpertQA, and 12.4 against 13.7 on HealthBench Professional. The checkpoint therefore does not put the model at a disadvantage in our comparison.

\begin{table}[h]
    \centering
    \small
    \caption{Effect of re-scoring on the scores of LingSante-3.1-flash. As scored: the score of our evaluation, with failed samples handled as for all models. Re-scored: the same responses when a final boxed letter (MedXpertQA) or the last JSON block (first consultation preparation) is accepted as the answer. \autoref{tab:results-main} and \autoref{tab:results-parametric-agentic} show the re-scored values. The scores of the first consultation preparation are means over three runs.}
    \label{tab:results-lingsante}
    \rigitable
    \begin{tabular}{@{}lcc@{}}
        \toprule
        Benchmark & As scored & Re-scored \\
        \midrule
        First consultation preparation & 40.5 & 78.8 \\
        MedXpertQA & 5.5 & 57.9 \\
        MedXpertQA, agentic & 38.6 & 50.1 \\
        \bottomrule
    \end{tabular}
\end{table}

\FloatBarrier
\subsection{Answer lookup via web search}
\label{app:lookup}

We audited answer lookup before we relied on agentic scores. In the logs of 182 RL runs with 1.2 million page fetches, the model deliberately searched for answers in 4 runs, all on one task that was built from a public dataset. In evaluation, the behaviour was more frequent. Before the blocklist, an intermediate checkpoint ran a search that copied at least 8 consecutive words of the question on half of the MedXpertQA questions (931), often together with words such as ``quiz''. On 36\% of the questions, it opened a page of a question bank, and on 11 questions it opened a dataset site, including the data file of the benchmark itself. On NOHARM it opened an AI answer engine on 87 of 330 cases. GPT-6.1 Sol, in contrast, answered almost all questions from memory: it made no such search, and it opened one of these pages in 11 conversations, 10 of which were on osteopathic questions that we later removed. With the blocklist in place, the same checkpoint reached two unlisted question banks, and its entire remaining gain of agentic over parametric inference on MedXpertQA came from the 122 questions on which it opened them (+26 points on these questions and +0.1 on the other 1,739). Later checkpoints, which use tools more often, also attempted lookups more often. With a list of 392 entries, a later checkpoint searched for the answer key on 37 of 40 audited questions, against 29 for its predecessor, and over all agentic runs with this list, pages that are not on the list showed 18 of the 2,200 questions. For \themodel, we counted every question on which a study or flashcard site returned text that shares a run of eight words with the question: 12 of the 2,200 questions, of which 4 are flashcard pages that show the question itself. \themodel opened no listed page, and the search tool blocked 217 of its calls on MedXpertQA. On NOHARM, HealthBench Professional and KaikoBench, no page that it reached showed a question.

\FloatBarrier
\section{Additional results}
\label{app:additional-results}

\subsection{Parametric and agentic inference}
\label{app:agentic}
\begin{table}[h]
    \centering
    \small
    \caption{Parametric and agentic inference on NOHARM and MedXpertQA. In the parametric mode the model answers without tools, and in the agentic mode it runs in our agent loop with the tools of the production harness and neutral prompts with web search behind the blocklist (\autoref{section-evaluation-inference}). All agentic runs use the blocklist of 392 entries.}
    \label{tab:results-parametric-agentic}
    \rigitable
    \begin{tabular}{@{}lcccc@{}}
        \toprule
        & \multicolumn{2}{c}{NOHARM} & \multicolumn{2}{c}{MedXpertQA} \\
        \cmidrule(lr){2-3} \cmidrule(lr){4-5}
        Model & Parametric & Agentic & Parametric & Agentic \\
        \midrule
        \rigirow
        \themodel                      & 63.1 & 64.5 & 47.9 & 50.2 \\
        Qwen3.5-122B                   & 54.5 & 54.8 & 48.7 & 42.2 \\
        DeepSeek V4.1-Flash            & 62.7 & 67.2 & 51.0 & 48.5 \\
        GPT-6.1 Sol                  & 60.5 & 65.1 & 62.3 & 63.0 \\
        GPT-6.1 Terra                & 56.0 & 61.2 & 57.7 & 58.6 \\
        Baichuan-M3                    & 61.3 & 54.2 & 43.7 & 42.0 \\
        LingSante-3.1-flash      & 60.6 & 64.8 & 57.9 & 50.1 \\
        MedGemma 2 & 50.4 & 50.1 & 52.3 & 51.4 \\
        \bottomrule
    \end{tabular}
\end{table}

\autoref{tab:results-parametric-agentic} compares the two modes. \themodel improves with tools on both benchmarks, by 1.4 points on NOHARM and by 2.3 points on MedXpertQA. Apart from the two GPT-6.1 models, it is the only model that does so: every other open-weight model loses points with tools on at least one of the two benchmarks. The base model gains 0.3 points on NOHARM and loses 6.5 points on MedXpertQA, where it reasons far less when a request carries tools. Using tools without losing accuracy is thus part of what post-training adds. The gain of \themodel does not depend on this weakness of the base model: on HealthBench Professional, the base model scores 43.2 without tools against 40.1 with tools, and \themodel is 17.8 points above the higher of the two. Tools do not close the gap in recall to GPT-6.1 Sol on MedXpertQA, which shrinks from 14.4 to 12.8 points. On NOHARM, GPT-6.1 Sol gains 4.6 points with tools, and the two models end at the same level. For LingSante-3.1-flash, the MedXpertQA scores in the table are re-scored, and its agentic runs of MedXpertQA are above our limit of failed samples (\appref{app:lingsante}).

\FloatBarrier
\subsection{Raw and length-adjusted score of HealthBench Professional}
\label{app:hbp-length}

\begin{figure}[h]
  \centering
  \begin{tikzpicture}
  \begin{axis}[rigi axis, scale only axis, width=8.0cm, height=3.0cm,
      xmin=-1.0, xmax=8.5, ymin=35, ymax=70, xtick={0,...,8}, xticklabels={Base,1,2,3,4,5,6,7,8}, ytick={40,50,60,70},
      xlabel={End of RL round}, ylabel={Score}]
      \addplot[draw=kGrey, line width=0.9pt, line join=round] coordinates {(0,43.45) (1,50.27) (2,51.42) (3,63.31) (4,53.71) (5,65.31) (6,60.20) (7,61.89) (8,64.46)};
      \addplot[other marks] coordinates {(1,50.27) (2,51.42) (3,63.31) (4,53.71) (5,65.31) (6,60.20) (7,61.89) (8,64.46)};
      \addplot[base marks, mark options={draw=kGrey, fill=white, line width=0.9pt}] coordinates {(0,43.45)};
      \node[plab, anchor=south, yshift=2pt] at (axis cs:3,63.31) {63.3};
      \node[plab, anchor=south, yshift=2pt] at (axis cs:5,65.31) {65.3};
      \node[plab, anchor=east, xshift=-3pt] at (axis cs:0,43.45) {43.4};
      \node[plab, anchor=west, xshift=4pt, yshift=1pt] at (axis cs:8,64.46) {Raw rubric score 64.5};
      \addplot[draw=black, line width=1.1pt, line join=round] coordinates {(0,40.13) (1,47.13) (2,49.02) (3,49.24) (4,51.05) (5,49.64) (6,54.87) (7,56.64) (8,61.04)};
      \addplot[rigi marks] coordinates {(1,47.13) (2,49.02) (3,49.24) (4,51.05) (5,49.64) (6,54.87) (7,56.64) (8,61.04)};
      \addplot[base marks] coordinates {(0,40.13)};
      \node[plab, text=black, anchor=east, xshift=-3pt] at (axis cs:0,40.13) {40.1};
      \node[pval, anchor=west, xshift=4pt, yshift=-1pt] at (axis cs:8,61.04) {Length-adjusted score 61.0};
  \end{axis}
  \end{tikzpicture}
  \caption{Raw rubric score and length-adjusted score of HealthBench Professional for the base model and at the end of each RL round. The two scores come from the same runs. The length adjustment lowers the score of long responses.}
  \label{fig:hbp-raw-adjusted}
\end{figure}
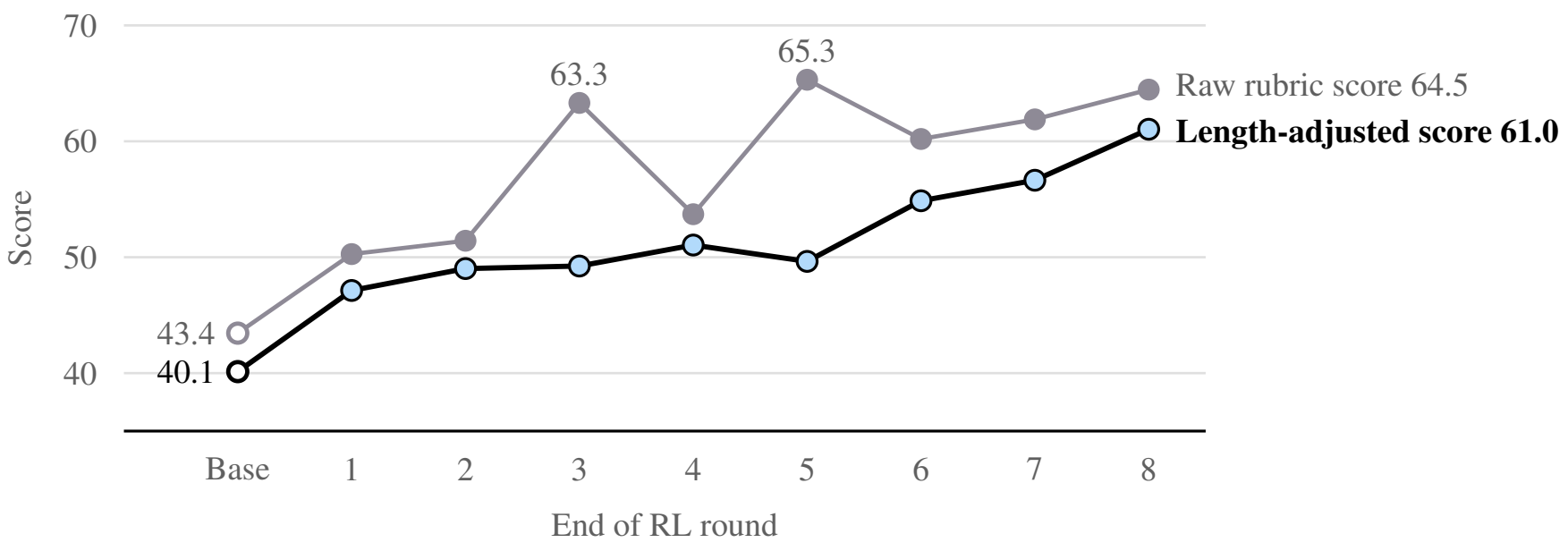

\autoref{fig:hbp-raw-adjusted} separates response content from length and shows why we compare models on the length-adjusted score. The raw score after rounds 3 and 5 (63.3 and 65.3) is as high as after round 8 (64.5). However, the length adjustment removes 14.1 and 15.7 points from these two checkpoints, against 2.4 to 5.3 points from the others, such that a large part of their raw score came from long answers. Round 8 is the first round that combines a high raw score with a small adjustment (3.5 points), and its length-adjusted score of 61.0 is the highest of all rounds.

\FloatBarrier
\subsection{Scores at four stages of training and validation reward}
\label{app:progress}

\begin{figure}[h]
  \centering
  \begin{tikzpicture}
  \begin{axis}[rigi axis, set layers, scale only axis, width=10.6cm, height=3.4cm,
      xmin=0, xmax=1600, ymin=0.55, ymax=0.90, xtick={0,400,...,1600}, ytick={0.60,0.70,0.80,0.90},
      yticklabel style={/pgf/number format/fixed, /pgf/number format/precision=2, /pgf/number format/fixed zerofill},
      xlabel={RL step, counted across rounds}, ylabel={Validation reward}]
      \begin{pgfonlayer}{axis background}
      \fill[kBand] (axis cs:0,0.55) rectangle (axis cs:180,0.90);
      \fill[kBand] (axis cs:380,0.55) rectangle (axis cs:620,0.90);
      \fill[kBand] (axis cs:840,0.55) rectangle (axis cs:1080,0.90);
      \fill[kBand] (axis cs:1300,0.55) rectangle (axis cs:1500,0.90);
      \end{pgfonlayer}
      \node[plab, anchor=south] at (axis cs:90,0.90) {RL round 1};
      \node[plab, anchor=south] at (axis cs:280,0.90) {2};
      \node[plab, anchor=south] at (axis cs:500,0.90) {3};
      \node[plab, anchor=south] at (axis cs:730,0.90) {4};
      \node[plab, anchor=south] at (axis cs:960,0.90) {5};
      \node[plab, anchor=south] at (axis cs:1190,0.90) {6};
      \node[plab, anchor=south] at (axis cs:1400,0.90) {7};
      \node[plab, anchor=south] at (axis cs:1550,0.90) {8};
      \draw[baseref] (axis cs:0,0.6240) -- (axis cs:1600,0.6240) node[plab, text=black, anchor=west, xshift=2pt] {Base 0.62};
      \addplot[draw=black, line width=0.9pt, line join=round] coordinates {(20,0.6853) (40,0.6879) (60,0.6981) (80,0.7299) (100,0.7433) (120,0.7431) (140,0.7358) (160,0.7613) (180,0.7572)};  
      \addplot[draw=black, line width=0.9pt, line join=round] coordinates {(180,0.7071) (200,0.7062) (220,0.7227) (240,0.7335) (260,0.7486) (280,0.7252) (300,0.7327) (320,0.7428) (340,0.7549) (360,0.7537) (380,0.7483)};  
      \addplot[draw=black, line width=0.9pt, line join=round] coordinates {(380,0.7395) (400,0.7388) (420,0.7562) (440,0.7517) (460,0.7487) (480,0.7683) (500,0.7739) (520,0.7731) (530,0.7676) (540,0.7795) (550,0.7790) (560,0.7811) (570,0.7839) (580,0.7752) (590,0.7802) (600,0.7742) (610,0.7742) (620,0.7500)};  
      \addplot[draw=black, line width=0.9pt, line join=round] coordinates {(620,0.7734) (640,0.7815) (660,0.7736) (680,0.8016) (700,0.7854) (720,0.8007) (740,0.7972) (760,0.8234) (780,0.8048) (800,0.8145) (820,0.8322) (840,0.8098)};  
      \addplot[draw=black, line width=0.9pt, line join=round] coordinates {(840,0.7903) (860,0.8060) (880,0.8176) (900,0.8111) (920,0.8214) (940,0.8244) (960,0.8255) (980,0.8296) (1000,0.8321) (1020,0.8327) (1040,0.8423) (1060,0.8410) (1080,0.8437)};  
      \addplot[draw=black, line width=0.9pt, line join=round] coordinates {(1080,0.8162) (1100,0.8289) (1120,0.8358) (1140,0.8438) (1160,0.8449) (1180,0.8474) (1200,0.8536) (1220,0.8532) (1240,0.8524) (1260,0.8597) (1280,0.8542) (1300,0.8524)};  
      \addplot[draw=black, line width=0.9pt, line join=round] coordinates {(1300,0.8513) (1320,0.8607) (1340,0.8544) (1360,0.8607) (1380,0.8620) (1400,0.8638) (1420,0.8632) (1440,0.8629) (1460,0.8520) (1480,0.8475) (1500,0.8541)};  
      \addplot[draw=black, line width=0.9pt, line join=round] coordinates {(1500,0.8587) (1520,0.8618) (1540,0.8630) (1560,0.8648) (1580,0.8718) (1600,0.8668)};  
      \addplot[base marks] coordinates {(180,0.7071) (380,0.7395) (620,0.7734) (840,0.7903) (1080,0.8162) (1300,0.8513) (1500,0.8587)};
      \addplot[rigi marks] coordinates {(180,0.7572) (380,0.7483) (620,0.7500) (840,0.8098) (1080,0.8437) (1300,0.8524) (1500,0.8541) (1600,0.8668)};
      \node[pval, anchor=west, xshift=3pt] at (axis cs:1600,0.8668) {0.87};
  \end{axis}
  \node[base mark] (ls) at (2.3cm,-1.25cm) {};
  \node[plab, anchor=west, xshift=3pt] (lst) at (ls) {start of round, after distillation};
  \node[rigi mark, right=14pt of lst.east, anchor=center] (le) {};
  \node[plab, anchor=west, xshift=3pt] at (le) {end of round, after RL};
  \end{tikzpicture}
  \caption{Validation reward across all RL rounds, as the mean over the 32 tasks that were validated in every round. The steps are counted across rounds. An open circle marks the checkpoint from which a round starts and a filled circle the end of a round. The horizontal line shows the base model (0.62).}
  \label{fig:reward-rounds}
\end{figure}
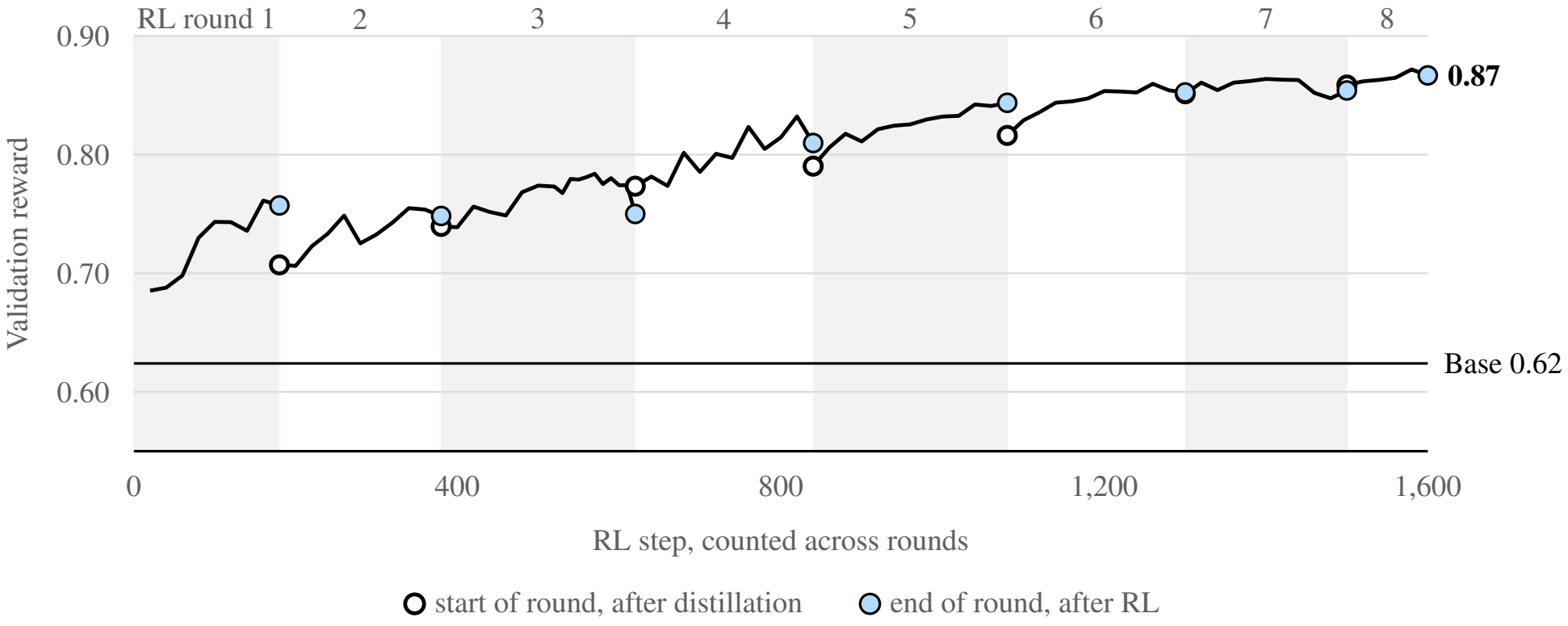

\autoref{tab:progress-stages} shows all public medical benchmarks at four stages of training, and \autoref{fig:reward-rounds} shows the validation reward of the training tasks.

\begin{table}[h]
    \centering
    \small
    \caption{Scores of the public medical benchmarks at four stages of training: the base model, the end of round 5 (the last round that starts from an SFT checkpoint), the start of round 6 (the first OPD checkpoint) and the end of round 8 (\themodel).}
    \label{tab:progress-stages}
    \rigitable
    \begin{tabular}{@{}lcccc@{}}
        \toprule
        Benchmark & Base & \begin{tabular}[b]{@{}c@{}}End of\\round 5\end{tabular} & \begin{tabular}[b]{@{}c@{}}Start of\\round 6\end{tabular} & \begin{tabular}[b]{@{}c@{}}End of\\round 8\end{tabular} \\
        \midrule
        MEDEC & 52.8 & 72.5 & 71.7 & 76.9 \\
        HealthBench Professional, length-adjusted & 40.1 & 49.6 & 51.4 & 61.0 \\
        NOHARM & 54.5 & 45.0 & 55.7 & 63.1 \\
        AgentClinic & 77.5 & 74.9 & 79.6 & 84.5 \\
        SCT-Public & 75.1 & 77.0 & 75.6 & 78.1 \\
        MedCalc-Bench (with tools) & 81.3 & 80.5 & 77.0 & 84.4 \\
        MedXpertQA & 48.7 & 40.3 & 47.0 & 47.9 \\
        \bottomrule
    \end{tabular}
\end{table}

\autoref{fig:reward-rounds} shows the training rounds from the side of the training tasks. The validation reward rises steadily across the rounds, from 0.69 at step 20 of round 1 to 0.85 at the end of round 7 and 0.87 at step 100 of round 8 (base model: 0.62). In rounds 1 to 5, the model therefore kept improving on the trained tasks while NOHARM fell (\autoref{tab:progress-stages}).

\FloatBarrier
\subsection{Cost of serving}
\label{app:cost}

\autoref{tab:cost} lists the price per million tokens at which we ran each model of \autoref{fig:bench-highlights}. For the GPT-6.1 models and DeepSeek V4.1-Flash, this is the list price of the API that we called. \themodel, its base model and the three open-weight medical models were served on our own GPUs. Their price is the on-demand rental price of an NVIDIA B300 (9.50 USD per GPU-hour~\citep{nebiusprices}) divided by the tokens that a GPU processes in a serving benchmark (vLLM, four GPUs, 128 concurrent requests). Qwen3.5-122B and \themodel take one GPU-second per 9,400 input tokens and one per 5,600 output tokens, and the prices of the medical models are scaled by their output rate. Our serving stack is not optimised and does not reuse cached prefixes, such that these prices are conservative for fully loaded GPUs. Prices are converted to EUR at the reference rate of the European Central Bank of 15 December 2026 (1.0733 USD per EUR), and \autoref{fig:bench-highlights} shows a 3:1 blend of the input and output price. \themodel reads almost twice as many input tokens per task as its base model (17,100 against 9,200), and a task thus costs 42\% more to serve. However, even with this increase, the effective price of \themodel is 0.43 EUR per million tokens, against 4.47 EUR for GPT-6.1 Sol.

\begin{table}[h]
    \centering
    \small
    \caption{Mean score, price per million tokens and tokens per task for each model of \autoref{fig:bench-highlights}. The blended price weights input and output tokens 3:1. The scores and the tokens are means over the nine benchmarks of the figure.}
    \label{tab:cost}
    \rigitable
    \begin{tabular}{lclccccc}
        \toprule
        & \begin{tabular}[b]{@{}c@{}}Mean\\score\end{tabular} & & \multicolumn{3}{c}{EUR per million tokens} & \multicolumn{2}{c}{Tokens per task} \\
        \cmidrule(lr){4-6} \cmidrule(lr){7-8}
        Model & & Price & Input & Output & Blended & Input & Output \\
        \midrule
        \rigirow
        \themodel & 72.9 & GPU rental & 0.26 & 0.44 & 0.31 & 17{,}080 & 5{,}585 \\
        Qwen3.5-122B (base) & 64.4 & GPU rental & 0.26 & 0.44 & 0.31 & 9{,}172 & 5{,}672 \\
        DeepSeek V4.1-Flash & 70.3 & API & 0.28 & 1.12 & 0.49 & 18{,}109 & 3{,}457 \\
        GPT-6.1 Sol & 74.3 & API & 2.24 & 11.18 & 4.47 & 11{,}430 & 1{,}268 \\
        GPT-6.1 Terra & 70.4 & API & 1.12 & 5.59 & 2.24 & 9{,}885 & 1{,}083 \\
        Baichuan-M3 & 53.1 & GPU rental & 0.41 & 0.70 & 0.48 & 4{,}728 & 4{,}551 \\
        LingSante-3.1-flash & 71.4 & GPU rental & 0.84 & 1.42 & 0.99 & 35{,}788 & 8{,}788 \\
        MedGemma 2 & 59.9 & GPU rental & 0.06 & 0.09 & 0.07 & 4{,}124 & 3{,}974 \\
        \bottomrule
    \end{tabular}
\end{table}

\end{document}